\documentclass[10pt,twocolumn,letterpaper]{article}

\PassOptionsToPackage{table}{xcolor}

\usepackage[pagenumbers]{cvpr}

\usepackage[table]{xcolor}
\usepackage{graphicx}
\usepackage{microtype}
\usepackage{amsmath}
\usepackage{amssymb}
\usepackage{booktabs}
\usepackage{multirow}
\usepackage{tabularx}
\usepackage{float}
\usepackage{placeins}
\usepackage{subcaption}
\usepackage{enumitem}
\usepackage{tikz}
\usetikzlibrary{arrows.meta,positioning,fit,calc}
\usepackage[T1]{fontenc}

\definecolor{paperblue}{HTML}{356F9F}
\definecolor{papergreen}{HTML}{347D6C}
\definecolor{papergold}{HTML}{B0782C}
\definecolor{paperink}{HTML}{28323C}
\definecolor{papergray}{HTML}{F3F5F6}

\setlist[itemize]{leftmargin=*,topsep=3pt,itemsep=2pt,parsep=0pt}
\newenvironment{prompttemplate}
  {\begin{quote}\footnotesize\ttfamily\raggedright}
  {\end{quote}}

\definecolor{cvprblue}{rgb}{0.21,0.49,0.74}
\usepackage[pagebackref,breaklinks,colorlinks,allcolors=cvprblue]{hyperref}

\newcommand{\arxivtext}[2]{#1}

\renewcommand{\arxivtext}[2]{#2}

\def\confName{CVPR}
\def\confYear{2027}

\definecolor{rulerPtop}{HTML}{FBD96B}\definecolor{rulerPbottom}{HTML}{F2B93B}\definecolor{rulerPink}{HTML}{16181D}
\newlength{\rulerPh}\newlength{\rulerPw}
\newcommand{\rulerP}{{\setlength{\rulerPh}{\fontcharht\font`P}\setlength{\rulerPw}{\fontcharwd\font`P}%
  \ifdefined\pdfliteral\rlap{\pdfliteral direct{3 Tr}P\pdfliteral direct{0 Tr}}\fi\makebox[\rulerPw][l]{\kern.025\rulerPw\tikz[x=.0125\rulerPw, y=.01\rulerPh, baseline=0pt, line join=round]{%
    \shadedraw[top color=rulerPtop, bottom color=rulerPbottom, draw=rulerPink, line width=.03\rulerPh]
      (21,100) -- (44,100) arc[start angle=90, end angle=-90, radius=29] -- (21,42) -- (21,61) -- (44,61)
      arc[start angle=-90, end angle=90, radius=10] -- (21,81) -- cycle;
    \shadedraw[top color=rulerPtop, bottom color=rulerPbottom, draw=rulerPink, line width=.03\rulerPh,
      rounded corners=.015\rulerPh] (0,0) rectangle (21,100);
    \draw[rulerPink, line width=.022\rulerPh, line cap=round]
      (0,90)--(5,90) (0,80)--(5,80) (0,70)--(5,70) (0,60)--(5,60) (0,50)--(9,50) (0,40)--(5,40)
      (0,30)--(5,30) (0,20)--(5,20) (0,10)--(5,10) (29,100)--(29,95.5) (29,42)--(29,46.5) (37,100)--(37,95.5)
      (37,42)--(37,46.5) (55.10,97.79)--(53.38,93.64) (64.51,91.51)--(61.32,88.32) (70.79,82.10)--(66.64,80.38) (73.00,71.00)--(65.50,71.00) (70.79,59.90)--(66.64,61.62)
      (64.51,50.49)--(61.32,53.68) (55.10,44.21)--(53.38,48.36);
  }}}}
\title{Be \texorpdfstring{\rulerP}{P}recise: Enriching Pretrained Generators with Structured Attribute Control}

\author{%
Hao Phung$^{1}$\quad
Fengbei Liu$^{1}$\quad
Ilan Richter$^{2}$\\
Deborah Estrin$^{1,3}$\quad
Mert R. Sabuncu$^{1,3}$\quad
Hadar Averbuch-Elor$^{1}$\\[4pt]
$^{1}$Cornell University\qquad
$^{2}$Columbia University Irving Medical Center\qquad
$^{3}$Weill Cornell Medicine\\[4pt]
Project page: \url{https://cornell-vailab.github.io/BePrecise/}
}

\begin{document}

\makeatletter
\g@addto@macro\@maketitle{%
  \begin{minipage}{\textwidth}
    \centering
    \includegraphics[width=\linewidth,trim=0 0 8bp 0,clip]{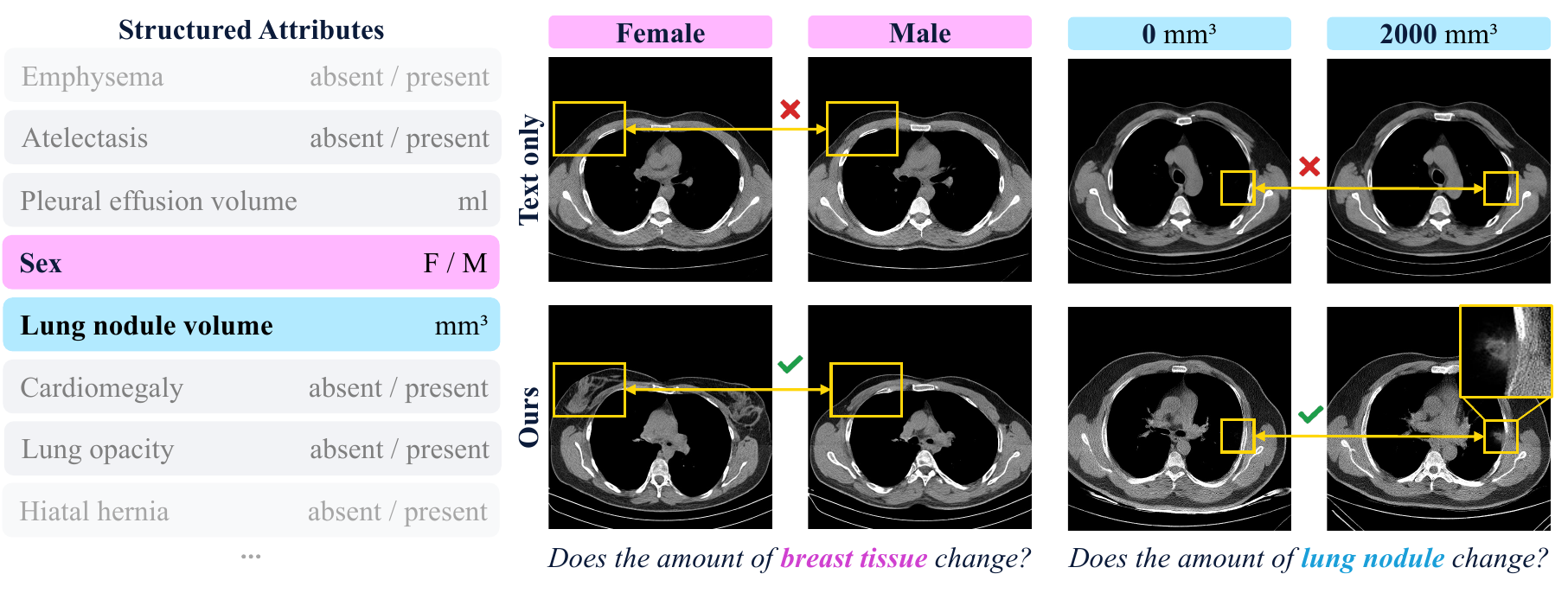}
    \vspace{-20pt}
    \captionof{figure}{
    We introduce a lightweight structured attribute encoder that enriches pretrained generative models with precise control over numerical and categorical attributes across diverse domains. Representative structured attributes for 3D chest CT generation are shown on the left. As illustrated on the right, our approach (bottom) faithfully reflects specified changes in the \textcolor[HTML]{D040D0}{sex} and \textcolor[HTML]{1A9FD9}{lung nodule volume} attributes. By contrast, text-only conditioning (top) produces little corresponding visual change. %
    }
    \label{fig:Teaser}
  \end{minipage}
  \vspace{6pt}
}
\makeatother
\maketitle
\addtocontents{toc}{\protect\setcounter{tocdepth}{-1}}

\begin{abstract}
Modern generative models increasingly emphasize open-ended control through natural language. Yet, many real-world applications demand a different capability: the ability to precisely generate content according to a well-defined set of domain-specific attributes. Achieving such control requires learning how numerical measurements and categorical labels manifest visually, as well as how their interdependencies shape the generated content. To this end, we propose a lightweight conditioning framework that enriches pretrained generators with domain-specific attribute control. Our unified attribute encoder %
guides a generative backbone through complementary pathways of global feature modulation and fine-grained attribute-level cross-attention. Extensive experiments across diverse domains, including 3D chest CT synthesis and satellite image generation, demonstrate substantial improvements in generation quality and attribute adherence over text-only conditioning. Moreover, we demonstrate the downstream utility of our approach by using attribute-controlled synthetic CT volumes to augment training data and improve clinical screening performance.

\end{abstract}

\section{Introduction}
\label{sec:intro}
Pretrained generative models~\cite{labs2025flux,esser2024scaling,wan2025wan} can now synthesize remarkably realistic visual content. However, visual realism alone does not guarantee that generated content faithfully reflects precise, domain-specific attributes. Consider, for example, generating a chest CT volume with patient demographic characteristics or a particular lung nodule size (Figure \ref{fig:Teaser}). Such attributes are not merely descriptive details; they correspond to anatomical properties that should be faithfully represented in the generated scan. Similar requirements arise in other domains, such as satellite image generation~\cite{khanna2024diffusionsat}, where acquisition metadata and geographic attributes influence the visual appearance and spatial structure of the resulting image. 

Precise control over domain-specific attributes requires learning how numerical measurements and categorical labels translate into specific visual properties. This challenge is further compounded by dependencies among attributes, whose interactions can jointly influence the generated content. A straightforward approach is to express these attributes through natural-language prompts and fine-tune pretrained generative models on domain-specific data paired with such textual descriptions. However, general-purpose text representations do not explicitly capture the domain-specific meanings, values, and interdependencies of these attributes, placing the burden of learning these complex relationships on the generative backbone. 

To alleviate this burden, we propose enriching pretrained generative backbones with a lightweight conditioning framework that explicitly learns how individual domain-specific attributes and their interdependencies shape visual content. Specifically, we introduce a unified attribute encoder that maps numerical and categorical attributes into dedicated tokens, which are jointly processed to capture cross-attribute relationships while preserving their individual representations. The resulting representations guide generation through two complementary pathways: a global summary token modulates the generator's features, while individual attribute tokens provide fine-grained control through an additional cross-attention branch. Importantly, these capabilities are learned through lightweight adaptation while keeping the pretrained generative backbone frozen, allowing the model to leverage its existing generative priors.

Extensive experiments across diverse domains, including 3D chest CT synthesis, satellite image generation, and character video generation, demonstrate that our approach enables substantially more faithful control over domain-specific attributes than text-only conditioning. For example, as illustrated for chest CT synthesis in Figure \ref{fig:Teaser}, our method accurately reflects variations in numerical attributes, such as lung nodule volume, as well as categorical attributes, such as male and female, whereas text-only conditioning produces little corresponding visual change. Moreover, we demonstrate the downstream utility of our approach by using synthetic CT volumes generated with precise attribute control to augment training data and improve clinical screening performance.

Explicitly stated, our contributions are:\footnote{Code and models will be released upon acceptance.}
    \begin{itemize}
      \item A unified encoder that represents numerical measurements and categorical labels as field-specific tokens, modeling their dependencies while retaining each field's identity.
      \item A plug-in attribute interface that adds structured control to existing pretrained generators while keeping their backbone weights fixed. The same attention-based design supports diffusion transformers and 3D U-Nets, including generators without a text-conditioning pathway.
      \item Improved generation quality and attribute adherence across CT volumes, satellite images, and character videos, and improved downstream abnormality classification with attribute-conditioned CT augmentation compared with an equal number of text-conditioned synthetic scans.
    \end{itemize}

\section{Related Work}
\label{sec:related-work}

\paragraph{Text-Conditioned Generation.}
Text conditioning underpins many recent advances in visual generation, providing a flexible interface for specifying content across images~\cite{rombach2022highresolution,esser2024scaling,labs2025flux}, videos~\cite{ho2022video,wan2025wan}, and 3D assets~\cite{xiang2024trellis,yang2024hunyuan3d}.
Building upon these foundation models, substantial work explores how to make language-based control more precise. Text-driven image editing, for instance, extends language conditioning to modifying existing visual content while preserving relevant source  information, through image inversion~\cite{mokady2023null,kawar2023imagic}, attention manipulation~\cite{hertz2023prompt,tumanyan2023plug}, or training on paired edit instructions and target images~\cite{brooks2023instructpix2pix,sheynin2024emu}. Another line of work enables continuous control over concepts or editing behavior by either manipulating feature directions~\cite{gandikota2024concept,dalva2024noiseclr,gandikota2025sliderspace} or adjusting edit strength to modulate visual appearance~\cite{parihar2026kontinuous,zarei2026slideredit}.
Additionally, a separate direction rather enriches the conditioning descriptions themselves by using structured caption. This allows to organizes scene content, appearance, and composition into rich captions~\cite{betker2023improving,li2024if}, consistent templates~\cite{merchant2025structured,hsieh2024graph} or detailed JSON schemas~\cite{gutflaish2025fibo,agarwal2026cosmos}, improving the specificity and coverage of textual condition. Complementary approaches associate textual descriptions with individual objects or regions using spatial guidance, such as segmentation mask or bounding boxes, improving control over object placement, attribute binding, and scene composition ~\cite{li2023gligen,zheng2023layoutdiffusion,sella2025instancegen,wang2024instancediffusion}.
These directions provide increasingly expressive interfaces for describing and arranging visual content. Our work addresses a complementary conditioning setting: domain-specific records containing numerical measurements and categorical labels. Rather than expressing these attributes through text, we encode them directly with field-specific embeddings and jointly model their dependencies, injecting such structured-attribute information into the pretrained generative models.

\paragraph{Attribute-Conditioned Generation.}
Attribute-conditioned generation specifies desired output properties directly through numerical measurements or categorical labels. Early approaches such as CcGAN~\cite{ding2021ccgan} and CCDM~\cite{ding2025ccdm} study conditioning on a single continuous label, such as age or rotation angle. More closely related to our adaptation setting, AttriCtrl~\cite{chen2025attrictrl} and
Att-Adapter~\cite{cho2025att} introduce attribute controls
into pretrained diffusion models through lightweight modules. 
AttriCtrl learns separate value encoders for scalar aesthetic attributes and combines their token embeddings with text conditioning. Att-Adapter, on the other hand, learns a joint, stochastic attribute representation through a conditional variational autoencoder and injects it through a separate cross-attention branch. However, most of these methods are evaluated on simple, small-scale domains such as cars and faces, with limited generalization to more diverse and complex settings such as medical imaging.
In contrast, we propose a attribute-conditioning framework that works well across diverse and complex domains.
Specifically, our framework represents numerical and categorical fields as dedicated tokens and jointly models their values and dependencies, avoiding interference from auxiliary latent sampling or from mixing attribute and text tokens within a shared conditioning pathway, as in prior work.

\paragraph{Domain-Specific Conditioning.}
Beyond general-purpose visual synthesis, domain-specific generation often requires conditioning on a fixed set of inputs with concrete meanings within the target application.
Examples include tempo and chord sequences in music
generation~\cite{lan2024musicongen},
target physical properties in molecular
generation~\cite{hoogeboom2022equivariant},
clinical findings and patient characteristics in medical
imaging~\cite{hamamci2024generatect,puglisi2024brlp,van2026conflux},
and geographic metadata in satellite
imaging~\cite{khanna2024diffusionsat,parihar2026flowsat}.

Here, we provide additional discussion on the latter two domains, which are included
to our evaluation.
In medical imaging, GenerateCT and Text2CT condition chest CT synthesis
on clinical descriptions~\cite{hamamci2024generatect,guo2025text2ct}.
Unlike text-conditioned approaches, MAISI conditions volumetric CT synthesis on body region and voxel spacing~\cite{guo2025maisi}.
BrLP~\cite{puglisi2024brlp} conditions brain MRI synthesis on
demographics and regional brain volumes, while
CONFLUX~\cite{van2026conflux} conditions chest CT synthesis on
binary findings and categorical metadata.
Both approaches require training domain-specific autoencoders
and generators from scratch, followed by an additional post-training stage. %
In satellite imaging, DiffusionSat and
FlowSat~\cite{khanna2024diffusionsat,parihar2026flowsat}
condition generation on geographic and acquisition metadata,
such as location, scene category, and ground sampling distance.
These works develop conditioning mechanisms tailored to particular models and applications. 
Our method instead provides a unified attribute-conditioning interface across these domains, learning field-specific representations and their dependencies through lightweight
adaptation while keeping the powerful pretrained backbone frozen.

\section{Method}
\label{sec:method}

\begin{figure*}[t]
  \centering
  \includegraphics[width=\textwidth]{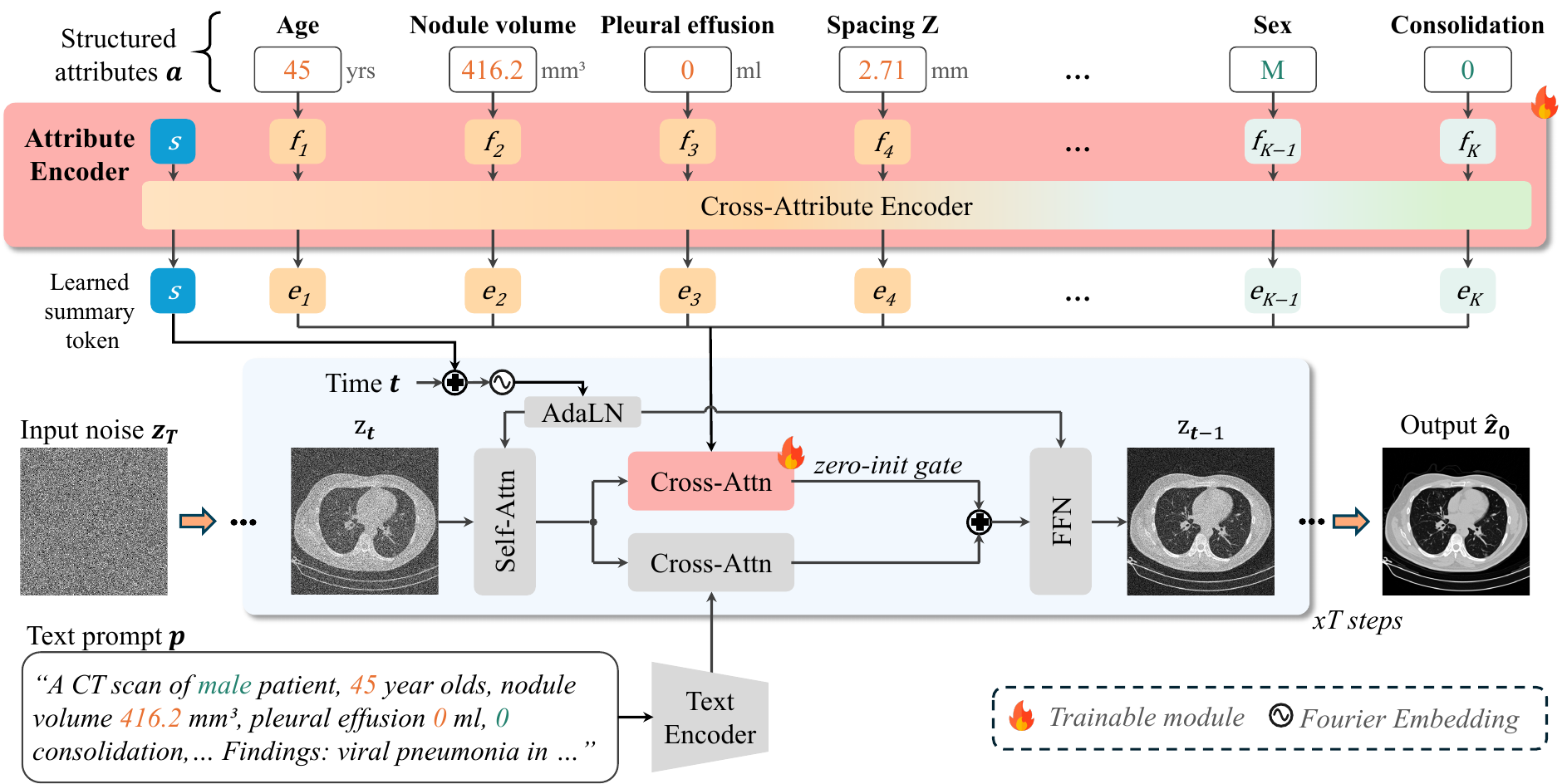}
  \caption{Overview of our method. Numerical and categorical attributes are encoded by their corresponding encoder $\{f_i\}_1^K$. The attribute tokens $\{e_i\}_1^K$ and a learned summary token $s$ are processed jointly. The resulting summary token modulates generator features, while the contextualized attribute tokens guide an attribute  cross-attention branch. The conditioned generator transforms Gaussian noise $z_T$ into a clean latent $\hat{z}_0$, which is decoded to produce $\hat{x}$. %
  }
  \label{fig:method}
\end{figure*}

\paragraph{Problem Formulation.}
We aim to augment a pretrained generator with control over $K$ numerical and categorical fields. Let $\mathcal N$ and $\mathcal C$ index the numerical and categorical fields, respectively. An attribute record is
\begin{equation}
  \mathbf{a}=(a_1,\ldots,a_K),\qquad
  a_i\in
  \begin{cases}
    \mathbb{R}, & i\in\mathcal{N},\\
    \{1,\ldots,C_i\}, & i\in\mathcal{C},
  \end{cases},
  \label{eq:attribute-domain}
\end{equation}
where $C_i$ is the number of categories for field $i$. As illustrated in \cref{fig:method}, age and nodule volume are numerical fields, whereas sex and the presence of lung consolidation are categorical fields. For notational simplicity, we assume complete records in this formulation. %

Given an attribute record $\mathbf a$, our goal is to synthesize an image, video, or CT volume that reflects the supplied attributes. For backbones that support text conditioning, an optional prompt $p$ can provide additional context. The pretrained backbone weights remain frozen during adaptation, and the generator's original conditioning pathways are retained. We introduce new learnable modules that encode and inject the conditioned attributes $\mathbf{a}$ (\cref{fig:method}).

\paragraph{Attribute Representation.}
Each field has its own encoder $f_i$, which maps its value to an input token:
\begin{equation}
  \tilde{\mathbf e}_i=f_i(a_i)\in\mathbb R^d,
  \label{eq:attribute-embeddings}
\end{equation}
where $d$ is the embedding dimension. For numerical fields, $f_i$ is first normalized using the training-set mean and standard deviation, then mapped to fixed Fourier features and passed through an MLP projection layer (\arxivtext{see details in the supplementary material}{see \cref{sec:supp-attribute-encoding}}). For categorical fields, $f_i$ is mapped to a corresponding token embedding using an embedding lookup table.
When a field is missing, its input token is replaced with a learned null token specific to that field, and the field is also omitted from the text prompt $p$ when one is used.

To capture global information of all attribute tokens, we prepend a learnable summary token $\mathbf s_0$ to the field tokens and process them jointly:
\begin{equation}
  (\mathbf s,\mathbf e_1,\ldots,\mathbf e_K)
  =\mathcal E(\mathbf s_0,\tilde{\mathbf e}_1,\ldots,\tilde{\mathbf e}_K),
  \label{eq:attribute-interaction}
\end{equation}
where $\mathcal E$ is the cross-attribute encoder in \cref{fig:method}, and $\mathbf H=[\mathbf e_1,\ldots,\mathbf e_K]^{\mathsf T}\in\mathbb R^{K\times d}$ stacks the output field tokens as a sequence. Following condition dropout in classifier-free guidance (CFG)~\cite{ho2021classifierfree}, we randomly replace individual fields with their null tokens during training, which supports generation from incomplete records and reduces overfitting. Thus, our method can generate data from incomplete attribute records.

We next describe how the summary token and field tokens are used to condition the pretrained generator through complementary pathways: global conditioning and an attribute cross-attention layer.

\paragraph{Global Conditioning.}
The summary token $\mathbf{s}$ provides global context that guides the pretrained backbone by modulating its intermediate features. A learned projection $\phi_a$ is introduced to project the $\mathbf{s}$ into the existing timestep-dependent modulation, as follow: 
\begin{equation}
  F'=\operatorname{AdaLN}(F_t,t,\phi_a(\mathbf s)),
  \label{eq:global-conditioning}
\end{equation}
where $F_t$ denotes generator features at timestep $t$, and $\operatorname{AdaLN}$ denotes the feature modulation function using adaptive layer normalization~\cite{peebles2023scalable}. The summary projection is zero-initialized to preserve the pretrained behavior at initialization. %

\paragraph{Attribute Cross-Attention.}
The pretrained cross-attention, denoted by $\mathcal A_0(F_t,p)$, conditions generator features $F_t$ on text-encoder representations of $p$. Since the attribute tokens $\mathbf H$ are produced by a separately learned encoder, injecting them directly into the pretrained text-attention pathway could interfere with its learned text-conditioning behavior. We therefore keep the pretrained cross-attention branch unchanged and introduce a separate attribute cross-attention module $\mathcal A_a(F_t,\mathbf H)$. It is initialized by cloning the backbone's pretrained cross-attention layer. This design provides a dedicated pathway for incorporating field-specific attribute information while preserving the backbone's original text conditioning.

To integrate the attribute conditioning, a learned token projection $\phi_e$ is used to map $\mathbf H$ to the expected conditioning dimension of the copied attention. The attribute branch $\mathcal A_a$ forms queries from $F_t$ using the backbone's feature normalization, and keys and values from the projected field tokens. Its output is then combined with the pretrained text-attention update through a gated residual:
\begin{equation}
  F'=F_t+\mathcal A_0(F_t,p)+w\tanh(\gamma)\mathcal A_a(F_t,\mathbf H),
  \label{eq:attribute-cross-residual}
\end{equation}
where $\gamma$ is a learned scalar gate parameter. The residual multiplier $w$ is fixed to $1$ during training and defaults to $1$ at inference, where it can be adjusted to control the attribute-attention contribution. The combined features then pass through the subsequent feed-forward layer.

We initialize $\gamma=0$, following GLIGEN~\cite{li2023gligen}, thus  Equation~(\ref{eq:attribute-cross-residual}) reduces to the original attention pass. Together with the zero-initialized summary projection $\phi_a$, this preserves the pretrained generator's behavior for both added conditioning paths during early training. The gate is subsequently learned jointly with the attribute branch. %

\begin{table*}[!t]
    \caption{Sprites synthesis results. BG denotes background, and Bottom/Top denote bottomwear/topwear. $\Delta$ (mean absolute error) and categorical accuracy measure agreement between the input attributes and those predicted by trained attribute predictors from generated samples.}
    \label{tab:sprites-conditioning-quality}
    \centering
    \footnotesize
    \setlength{\tabcolsep}{1.5pt}
    \renewcommand{\arraystretch}{1.1}
    \begin{tabularx}{\textwidth}{@{}>{\raggedright\arraybackslash}X*{18}{r}@{}}
        \toprule
        & \multicolumn{4}{c}{Generation Quality} & \multicolumn{7}{c}{Numerical Attributes - $\Delta$ $\downarrow$} & \multicolumn{7}{c}{Categorical Attributes - Accuracy $\uparrow$} \\
        \cmidrule(lr){2-5} \cmidrule(lr){6-12} \cmidrule(lr){13-19}
        Attribute input & FID $\downarrow$ & LPIPS $\downarrow$ & SSIM $\uparrow$ & PSNR $\uparrow$ & BG & Body & Bottom & Top & Hair & Scale & All & Body & Bottom & Top & Hair & Action & View & All \\
        \midrule
        Text & 29.91 & 0.118 & 0.684 & 16.94 & \textbf{0.010} & 0.082 & 0.101 & 0.064 & 0.094 & 0.179 & 0.077 & 69.7 & 90.7 & \textbf{99.7} & \textbf{100.0} & 98.7 & 100.0 & 93.1 \\
        \rowcolor{pink!30} w/ ours & \textbf{22.70} & \textbf{0.024} & \textbf{0.869} & \textbf{21.85} & 0.011 & \textbf{0.073} & \textbf{0.098} & \textbf{0.062} & \textbf{0.076} & \textbf{0.011} & \textbf{0.061} & \textbf{76.0} & \textbf{92.0} & 99.3 & 99.7 & \textbf{99.7} & 100.0 & \textbf{94.4} \\
        \bottomrule
    \end{tabularx}
\end{table*}

\begin{table}[!t]
  \caption{CT-RATE synthesis quality. FID ($\downarrow$) measures volume-level (3D) and slice-level (Axial, Coronal, Sagittal) quality; Avg is the mean slice FID.}
  \label{tab:ct-synthesis-corrected-sampling}
  \centering
  \footnotesize
  \setlength{\tabcolsep}{2.5pt}
  \renewcommand{\arraystretch}{1.12}
  \begin{tabularx}{\linewidth}{@{}>{\raggedright\arraybackslash}Xr|rrrr@{}}
    \toprule
    \textbf{Method} & \textbf{3D} & \textbf{Axial} & \textbf{Coronal} & \textbf{Sagittal} & \textbf{Avg} \\
    \midrule
    MAISIv2~\cite{zhao2026maisiv2} & 0.33 & 0.88 & 0.92 & 1.04 & 0.95 \\
    \rowcolor{pink!30} \hspace{0.7em}w/ ours & \textbf{0.13} & \textbf{0.81} & \textbf{0.73} & \textbf{0.52} & \textbf{0.69} \\
    \midrule
    Text2CT~\cite{molino2026alignment} & 0.11 & 0.89 & 0.97 & 0.81 & 0.89 \\
    \rowcolor{pink!30} \hspace{0.7em}w/ ours & \textbf{0.05} & \textbf{0.71} & \textbf{0.44} & \textbf{0.43} & \textbf{0.53} \\
    \midrule
    Text baseline & 0.10 & 0.59 & 0.93 & 0.67 & 0.73 \\
    \rowcolor{pink!30} \hspace{0.7em}w/ ours & \textbf{0.09} & \textbf{0.54} & \textbf{0.83} & \textbf{0.63} & \textbf{0.66} \\
    \bottomrule
  \end{tabularx}
  \vspace{-2pt}
\end{table}

\paragraph{Training and Inference.}
We initialize the attribute cross-attention branch by copying the query, key, value, and output projections from the corresponding pretrained cross-attention layer.
For base models without text conditioning, we instead initialize the branch from the corresponding self-attention layer and repurpose it as cross-attention, with queries derived from visual features and keys and values from the attribute tokens.
Each copied projection is adapted through LoRA~\cite{lora}:
\begin{equation}
  \mathbf W=\mathbf W_0+\Delta\mathbf W,
  \qquad \operatorname{rank}(\Delta\mathbf W)\le r,
  \label{eq:attribute-lora}
\end{equation}
where $\mathbf W_0$ is the frozen copied weight and $\Delta\mathbf W$ is the trainable low-rank update, with rank $r$. Thus, we jointly optimize only the LoRA parameters in $\mathcal A_a$, the attribute encoder, summary-token projection $\phi_a$, attribute-token projection $\phi_e$, and residual gates, while keeping the pretrained backbone's weights frozen. %

We train these components using the backbone's flow-matching objective. Let $v_\theta$ denote the conditioned velocity predictor, where $\theta$ comprises the trainable parameters listed above. For each real training sample $x$, we obtain its clean latent representation $z_0$ using the encoder of the backbone's frozen autoencoder. We then sample Gaussian noise $\epsilon\sim\mathcal N(0,\mathbf I)$ and a timestep $t$ from the backbone's noise schedule, with maximum timestep $T$ (commonly at 1000). The flow-matching objective is
\begin{equation}
  \begin{aligned}
    z_t&=(1-t/T)z_0+(t/T)\epsilon,\\
    \mathcal L&=\mathbb E\!\left[
      \left\|v_\theta(z_t,t,p,\mathbf a)-(\epsilon-z_0)\right\|_2^2
    \right].
  \end{aligned}
  \label{eq:generation-objective}
\end{equation}
Here $t=0$ gives the clean latent and $t=T$ gives Gaussian noise. The predictor estimates velocity with respect to normalized time $t/T$. At inference, the generation starts from $z_T\sim\mathcal N(0,\mathbf I)$ and follows the backbone's iterative denoising process to obtain $\hat z_0$, which is decoded into $\hat{x}$.
By default, we keep the residual multiplier fixed at $w=1$ throughout denoising.

\begin{table}[!t]
  \caption{Satellite image generation results. \textit{$^{\dagger}$We implemented and adapted these methods for satellite imagery.}}
  \label{tab:satellite-generation-quality}
  \centering
  \footnotesize
  \setlength{\tabcolsep}{2pt}
  \renewcommand{\arraystretch}{1.15}
  \begin{tabularx}{\linewidth}{@{}l*{5}{>{\raggedleft\arraybackslash}X}@{}}
    \toprule
    & \multicolumn{3}{c}{Generation Quality} & \multicolumn{2}{c}{Image Retrieval} \\
    \cmidrule(lr){2-4} \cmidrule(lr){5-6}
    Method & FID $\downarrow$ & LPIPS $\downarrow$ & DINO $\uparrow$ & R@1 $\uparrow$ & R@10 $\uparrow$ \\
    \midrule
    DiffusionSat & 29.5 & 0.647 & 0.691 & 0.2 & 1.9 \\
    FlowSat & 24.9 & 0.632 & 0.709 & 2.9 & 15.5 \\
    Att-Adapter$^{\dagger}$ & 30.7 & 0.675 & 0.550 & 0.0 &	0.2 \\
    AttriCtrl$^{\dagger}$ & 21.0 & 0.603 & 0.753 & 12.5 & 46.2 \\
    \midrule
    Text baseline & 21.8 & 0.609 & 0.740 & 7.8 & 32.4 \\

    \rowcolor{pink!30} w/ ours & \textbf{20.5} & \textbf{0.601} & \textbf{0.754} & \textbf{13.5} & \textbf{48.0} \\
    \bottomrule
  \end{tabularx}
\end{table}

\begin{table}[!t]
  \caption{Downstream performance on CT-RATE using 1K real training scans, with or without 1K or 5K synthetic scans from the vanilla or the structure-conditioned Text2CT. Using synthetic outputs generated by our method consistently improves downstream performance.}
  \label{tab:ctrate-downstream}
  \centering
  \footnotesize
  \setlength{\tabcolsep}{6pt}
  \renewcommand{\arraystretch}{1.15}
  \begin{tabularx}{\linewidth}{>{\raggedright\arraybackslash}Xrrrr}
    \toprule
    Training data & AUROC & F1 & Precision & Recall \\
    \midrule
    1K real & 73.4 & 15.3 & 33.1 & 13.8 \\
    \midrule
    + 1K vanilla Text2CT & 73.6 & 7.39 & 14.6 & 6.30 \\
    \rowcolor{pink!30}+ 1K our Text2CT & \textbf{74.4} & \textbf{16.7} & \textbf{38.3} & \textbf{14.4} \\
    \midrule  
    + 5K vanilla Text2CT & 75.7 & 17.4 & \textbf{34.7} & 14.5 \\
    \rowcolor{pink!30}+ 5K our Text2CT & \textbf{76.3} & \textbf{18.2} & 33.2 & \textbf{14.8} \\
    \bottomrule
  \end{tabularx}
\end{table}

\section{Experiments}
\label{sec:experiments}
We evaluate our method on three public datasets: Sprites, CT-RATE, and fMoW. We first describe the experimental setup, then present generation results and the downstream utility of synthetic CT-RATE scans. Finally, we examine the contributions of our structured conditioning modules through ablation studies.
\subsection{Experimental Setup}
\paragraph{Toy Dataset: Video Character Data.}
We use the Sprites dataset~\cite{li2018disentangle}, which contains 1,296 character identities. We split these identities into 1,000 for training and 296 for validation and testing. During training, we generate 9,000 clips on the fly per epoch from 1,000 training identities, while keeping the 512 validation clips and 300 test clips fixed. Each clip has dimensions of $[8\times64\times64]$. The original dataset provides only six categorical attributes specify four appearance components (body, bottomwear, topwear, and hair), action, and view. 
We additionally introduce 16 numerical attributes: background RGB, RGB values for four appearance components, and a character scale.

\paragraph{CT Volumetric Data.} CT-RATE~\cite{ctclip} contains 46,394/3,002 training/validation chest CTs from 20,000/1,304 patients, paired with reports and finding labels. We evaluate on one scan per validation patient, yielding 1,304 samples. We resize each CT volume to $512\times512\times128$ using linear interpolation while preserving its original voxel-spacing ratio. We clip intensities to $[-1000,1000]$~HU and scale them to each model's VAE input range, including $[-1,1]$ for Wan (\arxivtext{see Supplementary Sec.~B.3.3}{{see \cref{sec:supp-ctrate-implementation}}}). This dataset has 26 attributes (7 numerical and 19 categorical), describing demographics and clinical characteristics.

\paragraph{Satellite Image Data.} Following FlowSat~\cite{parihar2026flowsat}, we use the fMoW dataset~\cite{fmow2018}, which provides triplets of images, captions, and acquisition metadata. The dataset contains 363K/53K/53K training/validation/test RGB images. Following FlowSat, we train on 200,000 images and evaluate on 10,000 test images at $512\times512$ resolution. The metadata includes 11 numerical attributes describing geographic location, ground sampling distance, cloud cover, acquisition date, illumination, and viewing geometry, along with 3 categorical attributes: scene category, country code, and scan direction.

\begin{figure}[t]
  \centering
  \includegraphics[width=\linewidth,trim=12bp 0 12bp 0,clip]{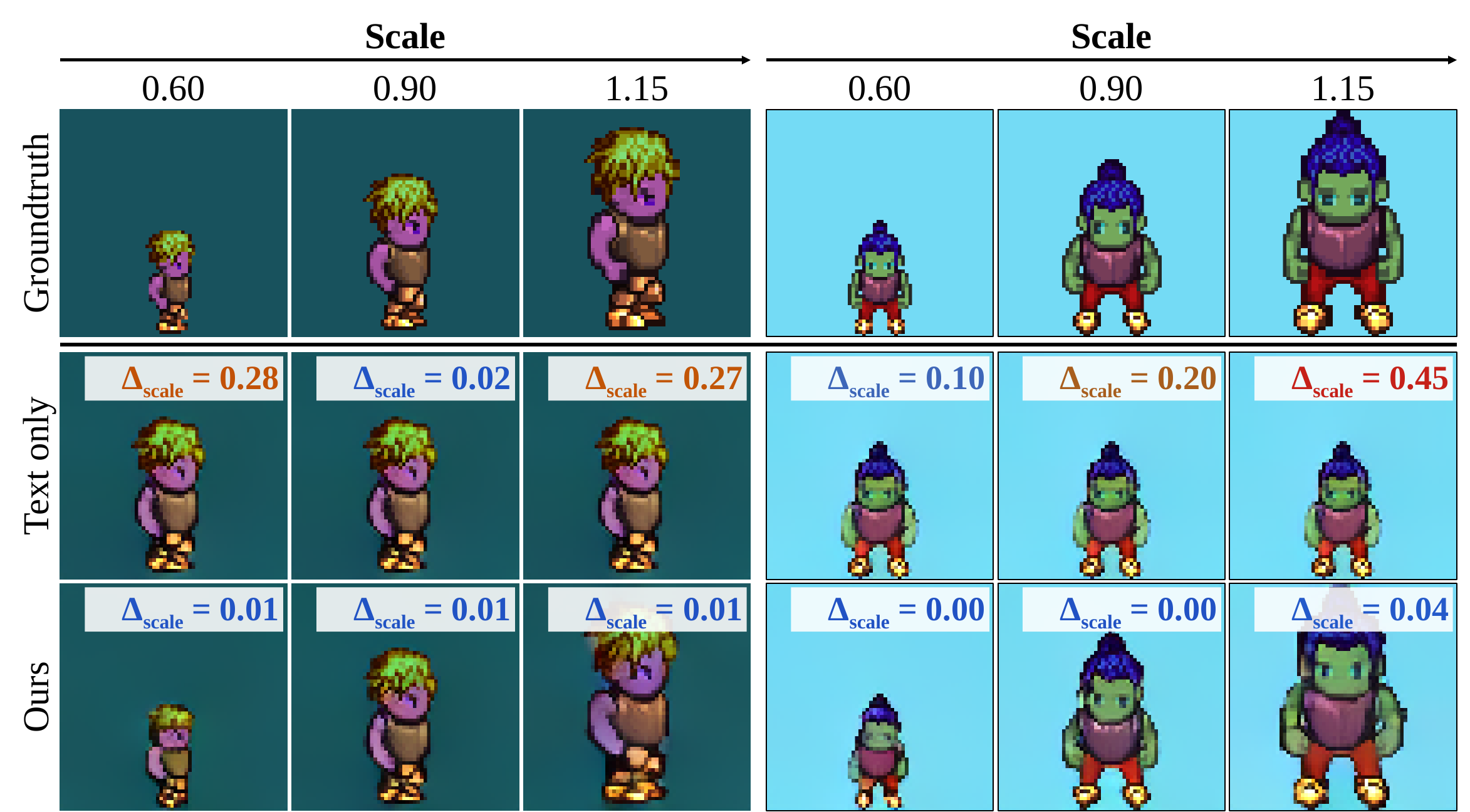}
  \caption{\textbf{Our method follows the target scale more accurately than the text-only baseline.} Both methods use the fine-tuned Sprites VAE decoder. A trained attribute regressor estimates scale error ($\Delta_{scale}$), with warmer colors indicating larger errors.}
  \label{fig:sprites-conditioning}
\end{figure}

\paragraph{Downstream Data.}
Following the CT-RATE benchmark~\cite{hamamci2026generalist}, we adopt CT-Net backbone~\cite{draelos2021ctnet} to classify 18 chest abnormalities from each CT volume.
This is a multi-label classification task, allowing multiple abnormalities to coexist in a single scan. 
To assess the utility of synthetic data, we compare training on 1K real scans alone with augmenting them using 1K or 5K synthetic scans from either vanilla Text2CT or our structure-conditioned variant.

\begin{figure}[t]
  \centering
  \includegraphics[width=\linewidth,trim=10bp 0 4bp 0,clip]{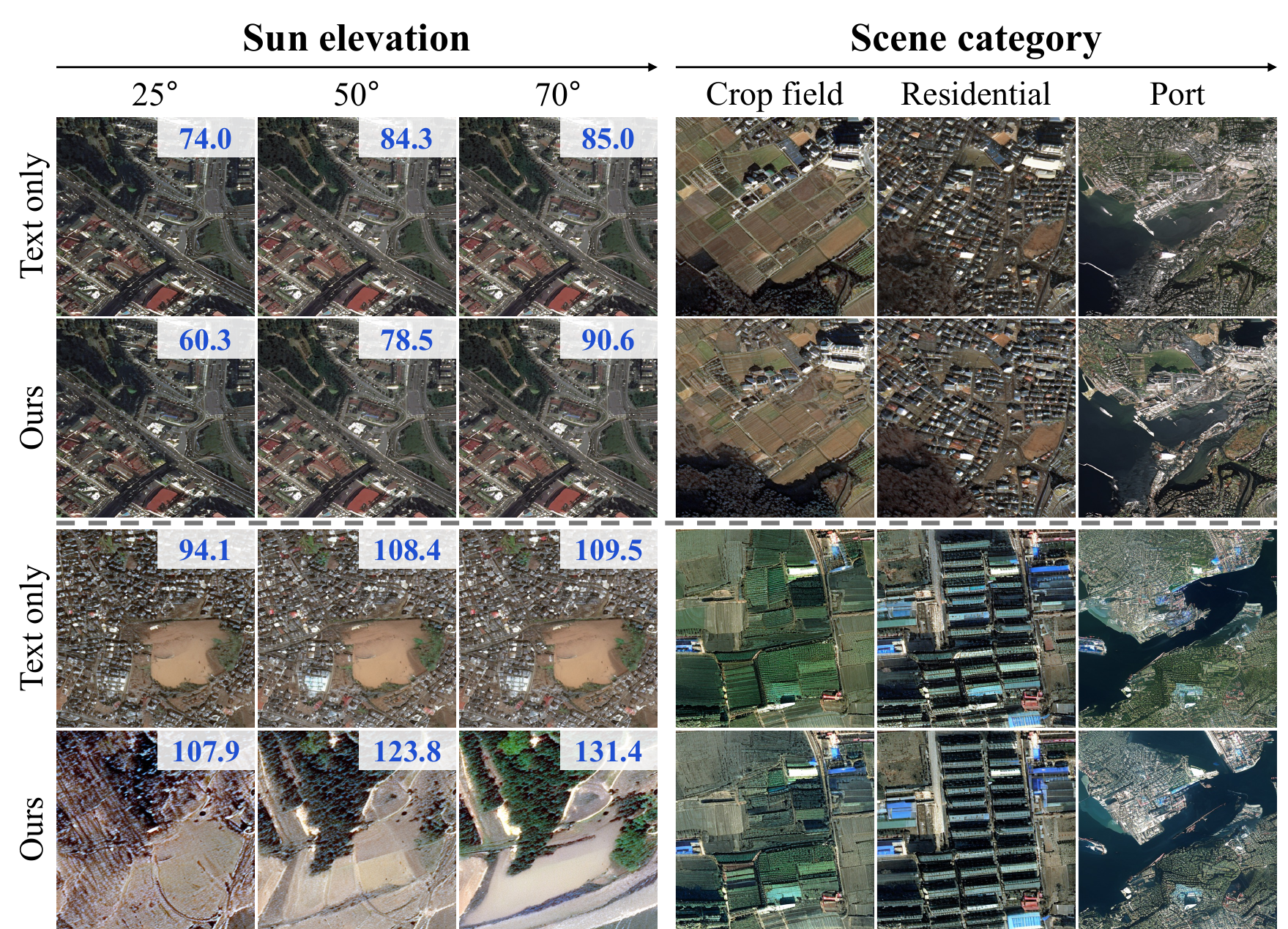}
  \caption{Satellite image synthesis with varying sun elevation (left) and scene category (right). Our method increases brightness according to sun elevation, while the text-only baseline changes little. For semantic scene categories, both methods yield similar results. Blue numbers report brightness.}
  \label{fig:satellite-qualitative-slider}
\end{figure}

\begin{figure*}[t]
  \centering
  \includegraphics[width=\textwidth,trim=8bp 0 2bp 0,clip]{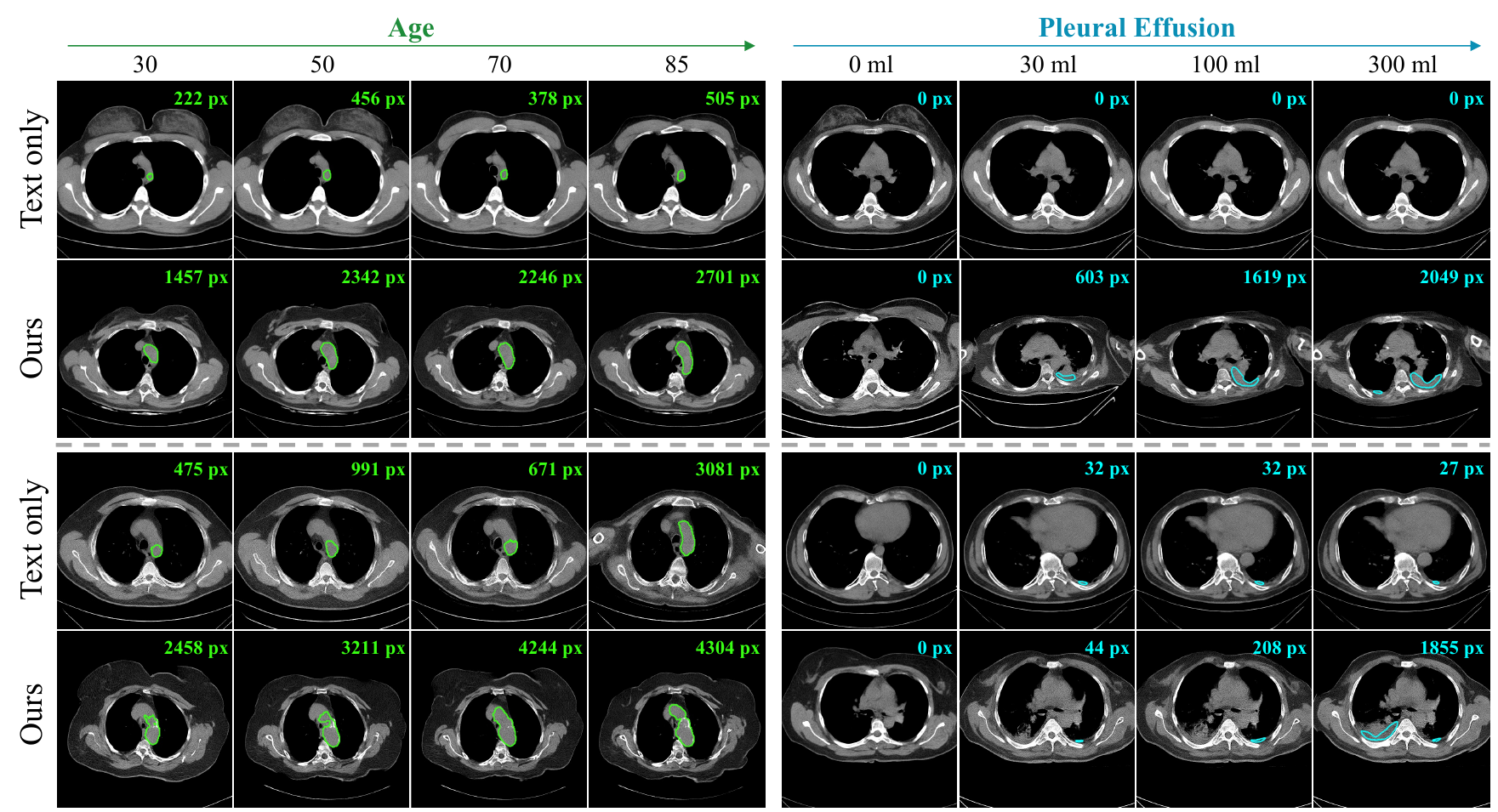}
  \caption{
  Qualitative CT synthesis with increasing age (left) and pleural effusion volume (right). \textcolor{green}{Green} contours highlight aortic regions, and \textcolor{cyan}{cyan} contours highlight pleural fluid, all are detected by segmentation models. Colored numbers report the pixel count of each mask, quantifying the segmented area in the displayed slice. Our method captures the expected increase in aortic size as the requested age increases. Similarly, increasing the requested pleural effusion volume produces the expected increase in visible pleural fluid.
  }
  \label{fig:ct-qualitative}
\end{figure*}

\paragraph{Baselines.}
We use Wan2.1-T2V-1.3B~\cite{wan2025wan} as the text-conditioned baseline for Sprites and CT-RATE, and Sana-600M~\cite{xie2025sana} for fMoW, comparing each against its structure-conditioned counterpart. On CT-RATE, we additionally evaluate MAISI~\cite{zhao2026maisiv2} and Text2CT~\cite{molino2026alignment}, with and without our conditioning modules. On fMoW, we also compare with FlowSat~\cite{parihar2026flowsat}, DiffusionSat~\cite{khanna2024diffusionsat}, Att-Adapter~\cite{cho2025att}, and AttriCtrl~\cite{chen2025attrictrl}. For downstream CT-RATE classification, we train CT-Net on real scans alone or with synthetic scans generated by the vanilla or structure-conditioned Text2CT.

\paragraph{Conditioning and Adaptation.}
Our Wan- and Sana-based text baselines verbalize attributes using dataset-specific templates; for CT-RATE and fMoW, we append these templates to the original reports or image captions. We obtain these baselines through LoRA fine-tuning and then initialize our structured variants from the resulting checkpoints. MAISI and Text2CT variants are initialized from their pretrained checkpoints. With our adaptation, we apply LoRA to the copied attribute cross-attention and directly train the attribute encoder, summary-token projection, and residual gates. For MAISI, which lacks text cross-attention, we initialize the attribute-attention branch from the pretrained self-attention's weights, using image features as queries and attribute tokens as keys and values.

\paragraph{Training Settings.}
We use separate optimizer groups for the LoRA adapters and newly added non-LoRA components. On Sprites, we train both the text baseline and our variant for 20K updates with a learning rate of $10^{-4}$. On CT-RATE, structured adaptation runs for 15K updates at the same learning rate for all trainable components. On fMoW, following FlowSat, we train for 25K updates with batch size 64, using learning rates of $10^{-4}$ for LoRA adapters and $3\times10^{-4}$ for the attribute encoder. For downstream classification, we fully fine-tune CT-Net for up to 50K updates with early stopping at a constant learning rate of $5\times10^{-5}$.

\paragraph{Evaluation Protocol and Metrics.}
For Sprites, we assess generation quality using Fr\'echet Image Distance (FID), LPIPS, SSIM, and PSNR. To measure attribute adherence, we train separate predictors for numerical and categorical attributes on the training split, then compare their predictions on generated clips with the requested attributes. We report mean absolute error ($\Delta$) for numerical attributes and accuracy for categorical attributes.
For CT synthesis, following Text2CT~\cite{molino2026alignment}, we compute 2.5D FID on axial, coronal, and sagittal slices using RadImageNet~\cite{radimagenet} features, and 3D FID on full volumes using CT-CLIP~\cite{ctclip} features. We report each slice-view FID and their overall mean. Lower FID indicates greater similarity between the generated and real data distributions.

For satellite images, we report FID for generation quality, and LPIPS and DINO similarity against paired ground-truth images. Lower FID and LPIPS and higher DINO indicate better performance. To evaluate correspondence with the requested scene, we retrieve each generated image’s paired real image in GeoRSCLIP feature space and report recall at ranks 1 and 10 (R@1 and R@10). For downstream CT-RATE classification, we report AUROC, F1, precision, and recall across the 18 abnormalities. AUROC is computed separately for each abnormality, measuring how well the model distinguishes positive from negative scans, and then averaged across abnormalities.

\arxivtext{Additional details are in the supplementary material.}{{See \cref{sec:supp-generation-implementation,sec:supp-ctrate-downstream} for implementation details.}}

\subsection{Video Character Generation Performance}
\Cref{tab:sprites-conditioning-quality} shows that adding structured conditioning improves all generation-quality metrics over the text baseline. For attribute adherence, our method achieves lower mean numerical error and higher mean categorical accuracy than the text baseline, with particularly strong gains in character scale. The qualitative examples in \cref{fig:sprites-conditioning} further illustrate this improved adherence to the requested attributes.

\subsection{CT Synthesis Performance}
Structured conditioning improves both volume-level and slice-level FID across all three backbones (see \cref{tab:ct-synthesis-corrected-sampling}), indicating higher similarity with the real CT feature distributions. Notably, Text2CT shows the largest reduction in mean slice-level FID, from 0.89 to 0.53.

\Cref{fig:ct-qualitative} qualitatively compares our strongest text baseline with our Text2CT variant as input age or pleural effusion volume increases. 
Our method produces more pronounced changes in the highlighted aortic regions as age increases and more visible pleural fluid as effusion volume increases. In contrast, the text-only baseline shows limited changes, highlighting the benefit of explicit structured conditioning for precise control.

\subsection{Satellite Image Generation Performance}
In \cref{tab:satellite-generation-quality}, our method achieves the best performance across all five metrics, substantially outperforming FlowSat and DiffusionSat, which are specifically designed for satellite image generation. Explicit structured-attribute conditioning improves satellite image quality and similarity metrics. It also strengthens correspondence with paired real scenes: retrieval R@10 increases from 32.4\% to 48.0\% over the text baseline. Compared with Att-Adapter~\cite{cho2025att}, originally demonstrated on smaller face and car datasets, our method achieves better performance on fMoW, whose conditioning attributes extend beyond individual objects to encompass scene semantics, geographic context, and acquisition conditions.

In addition, we adapt AttriCtrl's attribute-conditioning scheme to Sana-600M. Specifically, AttriCtrl encodes each field independently and concatenates the resulting tokens with the caption tokens for being processed by text cross-attention. In contrast, our method jointly contextualizes the attribute tokens to model cross-field dependencies, then conditions the pretrained backbone through two complementary pathways: global conditioning, where the summary token modulates features via AdaLN, and an attribute cross-attention branch that operates on the contextualized attribute tokens. As seen in \cref{tab:satellite-generation-quality}, our method lowers FID from 21.0 to 20.5 and raises R@10 from 46.2\% to 48.0\%.

\Cref{fig:satellite-qualitative-slider} compares control over the numerical sun elevation and the semantic scene category. As the sun elevation increases, our method captures the expected changes in lighting and shadows, while the text-only baseline generates nearly unchanged scenes. We further quantify this effect using image brightness, computed as $Y = 0.299R + 0.587G + 0.114B$, providing quantitative evidence of the observed trend. For semantic scene category, both methods achieve comparable control. These results show that structured conditioning complements the base text-conditioned model, with particularly clear benefits for numerical attributes.

Together with our improvement results on Sprites and CT, this comparison supports the applicability of our structured conditioning across diverse domains.

\subsection{Downstream Classification Performance}
\cref{tab:ctrate-downstream} show that our synthetic CT scans improve downstream classification over training with real data alone and achieve higher classification metrics than augmentation with the text-only Text2CT baseline at both synthetic-data budgets. With 1K synthetic scans, our method more than doubles F1 compared with the text conditioning (16.7 vs.\ 7.39), highlighting the value of structured conditioning for improving downstream performance. This advantage persists when scaling the synthetic dataset to 5K scans.

\setcounter{dbltopnumber}{2}

\begin{table}[!ht]
  \caption{Ablation on Sprites. Enc. denotes the attribute encoder and $\mathcal{A}_a$ denotes attribute cross-attention. $\dagger$ marks an encoder frozen at random initialization. $\Delta_{\mathrm{scale}}$ and $\Delta_{\mathrm{all}}$ denote mean absolute error for scale and across all numerical dimensions, respectively; $\mathrm{Acc}_{\mathrm{all}}$ is mean categorical accuracy (\%). The all-blank row is the text baseline.}
  \label{tab:sprites-conditioning-ablation-main}
  \centering
  \footnotesize
  \setlength{\tabcolsep}{1pt}
  \renewcommand{\arraystretch}{1.15}
  \begin{tabularx}{\linewidth}{@{}cccrrr|*{2}{>{\raggedleft\arraybackslash}X}|>{\raggedleft\arraybackslash}X@{}}
    \toprule
    Enc. & AdaLN & $\mathcal{A}_a$ & FID$\downarrow$ & LPIPS$\downarrow$ & PSNR$\uparrow$ & $\Delta_{\mathrm{scale}}\downarrow$ & $\Delta_{\mathrm{all}}\downarrow$ & $\mathrm{Acc}_{\mathrm{all}}\uparrow$ \\
    \midrule
    & & & 29.9 & 0.118 & 16.94 & 0.179 & 0.077 & 93.1 \\
    $\checkmark$ & $\checkmark$ & & 31.3 & 0.033 & 20.74 & 0.016 & 0.071 & 91.1 \\
    $\checkmark$ & & $\checkmark$ & 23.6 & 0.028 & 21.40 & 0.012 & 0.063 & \textbf{94.4} \\
    $\checkmark^{\dagger}$ & $\checkmark$ & $\checkmark$ & 30.3 & 0.071 & 17.84 & 0.092 & 0.075 & 91.1 \\
    \rowcolor{pink!30} $\checkmark$ & $\checkmark$ & $\checkmark$ & \textbf{22.7} & \textbf{0.024} & \textbf{21.85} & \textbf{0.011} & \textbf{0.061} & \textbf{94.4} \\
    \bottomrule
  \end{tabularx}
\end{table}

\subsection{Ablations}
We examine the contributions of our proposed components, including the attribute encoder, global conditioning through AdaLN, and attribute cross-attention $\mathcal{A}_a$ in \cref{tab:sprites-conditioning-ablation-main}. Removing any of these components worsens performance, with the largest degradation observed when $\mathcal{A}_a$ is removed, highlighting the importance of explicitly conditioning the generator on domain-specific attribute tokens. Moreover, freezing the randomly initialized attribute encoder throughout training also substantially degrades both FID and scale error.
These results show that learning attribute representations that capture both individual field values and cross-attribute dependencies is important for precise controlled generation. Together, these ablations validate the complementary roles of our proposed components in effectively integrating structured attribute conditioning into the pretrained generator.

\subsection{Limitations}
\label{sec:limitations}

Although our method achieves precise attribute-controlled generation across diverse domains, there remains room for improvement.
First, its effectiveness depends on the quality of the pretrained generative backbone. Second, our attribute encoder is relatively lightweight and trained jointly with the conditioning modules. Future work could explore stronger pretrained encoders to learn richer representations and cross-attribute dependencies, thus providing more informative conditioning signals to the generative backbones.

\section{Conclusion}
We presented a lightweight conditioning framework that enriches pretrained generative models with precise control over numerical and categorical attributes. Our unified attribute encoder captures field-specific information and cross-attribute dependencies, guiding a frozen generative backbone through complementary global modulation and attribute-level cross-attention. Our experiments across diverse domains and generative architectures demonstrate improvements in generation quality and attribute adherence, with benefits extending to downstream clinical screening tasks. More broadly, as generative models become increasingly general-purpose, we believe an equally important direction is to develop mechanisms through which they can efficiently acquire domain-specific expertise. Such specialized generators could become valuable tools not only for content creation, but also for scientific exploration through \emph{analysis by synthesis}, allowing researchers to systematically vary attributes of interest, explore their interactions, and synthesize data that is difficult or costly to acquire in the real world.

\section*{Acknowledgement}
This work was partially supported by funding from NewYork-Presbyterian for the NYP-Cornell Cardiovascular AI Collaboration. We gratefully acknowledge use of the research computing resources of the Empire AI Consortium, Inc, with support from Empire State Development of the State of New York, the Simons Foundation, and the Secunda Family Foundation~\cite{Bloom2025EmpireAI}. This work also utilized computational resources provided by the Cornell G3 AI computing cluster. Access to these resources was supported in part through the Cornell AI Initiative. We also gratefully acknowledge Jayant Raikhelkar, MD, of Advanced Heart Failure and Transplant Cardiology at Columbia University Irving Medical Center (jkr2146@cumc.columbia.edu), for his contribution to the internal cardiovascular dataset used in our preliminary research experiments.

{
  \small
  \bibliographystyle{ieeenat_fullname}
  \bibliography{main}
}

\clearpage
\appendix
\addtocontents{toc}{\protect\setcounter{tocdepth}{2}}
\clearpage
\raggedbottom
\makeatletter
\setlength{\@dblfptop}{0pt}
\setlength{\@dblfpsep}{18pt}
\makeatother

\begingroup
\renewcommand{\contentsname}{Outline}
\setcounter{tocdepth}{2}
\makeatletter
\renewcommand{\section}{\@startsection{section}{1}{\z@}{-1ex plus -0.5ex minus -.2ex}{0.8ex}{\large\bfseries}}
\makeatother
\small
\tableofcontents
\endgroup

\section{Additional Results}
\label{sec:supp-additional-results}

\subsection{Sprites with a Fine-Tuned VAE Decoder}
\label{sec:supp-sprites-vae}

\begin{figure}[t]
    \centering
    \includegraphics[width=\columnwidth]{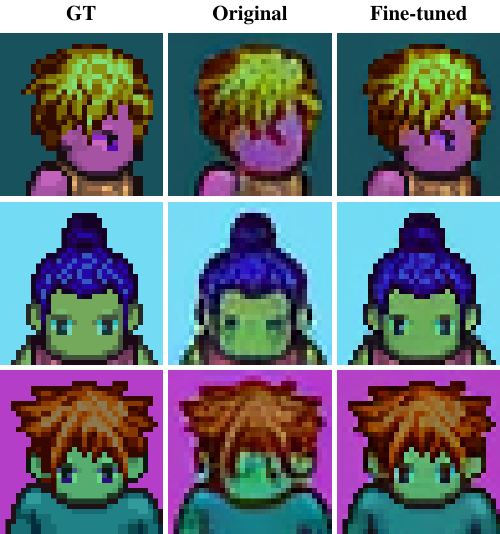}
    \caption{\textbf{Sprites reconstructions with the original and fine-tuned Wan2.1 VAE decoders.} Each row shows matching crops from a different $64\times64$ frame. Both decoders reconstruct the same frozen-encoder latents. The fine-tuned decoder better preserves small details such as the characters' eyes and hair textures.}
    \label{fig:sprites-decoder-reconstruction}
\end{figure}

At $64\times64$, the Wan2.1 VAE maps each frame to an $8\times8$ latent grid, and its decoder outputs results in artifact, such as the characters' eyes (\cref{fig:sprites-decoder-reconstruction}). Both models share this VAE, so the loss limits them in the same way. We therefore fine-tune only the decoder on Sprites dataset for 10K iterations with L1, LPIPS, and 3D PatchGAN losses (learning rate $5\times10^{-5}$, batch size 16). The encoder stays frozen, so the latents, and thus all trained generators (including text baseline and ours), are unchanged. As seen in \cref{fig:sprites-decoder-reconstruction}, the outputs of finetuned decoder are much better at preserving details such as eyes and hair textures. Additionally, on a subset of 20 test clips, the mean absolute reconstruction error falls from 7.76 to 3.97.

\Cref{tab:sprites-ftdec} re-evaluates both models on the 300 test clips with the same seeds as the Sprites results in the main paper; the rows with the fine-tuned decoder are the Sprites results reported in the main paper. The fine-tuned decoder lowers FID from 69.65 to 29.91 for the text-only baseline and from 57.32 to 22.70 for our model. It also raises categorical accuracy for both models, most for action (from 68.3\% to 99.7\% for our model). Overall, our model keeps its advantage: it lowers the mean numerical error from 0.077 to 0.061 and the scale error from 0.024 to 0.011, and raises the mean categorical accuracy from 82.7\% to 94.4\%. 
\begin{table*}[!t]
    \caption{Sprites synthesis results with the original and the fine-tuned VAE decoder. Both decoders share the frozen encoder, so each model's latents are unchanged and only decoding differs. Better results are shown in bold.}
    \label{tab:sprites-ftdec}
    \centering
    \footnotesize
    \setlength{\tabcolsep}{1.5pt}
    \renewcommand{\arraystretch}{1.1}
    \begin{tabular*}{\textwidth}{@{\extracolsep{\fill}}ll*{18}{r}@{}}
        \toprule
        & & \multicolumn{4}{c}{Generation Quality} & \multicolumn{7}{c}{Numerical Attributes - $\Delta$ $\downarrow$} & \multicolumn{7}{c}{Categorical Attributes - Accuracy $\uparrow$} \\
        \cmidrule(lr){3-6} \cmidrule(lr){7-13} \cmidrule(lr){14-20}
        Decoder & Input & FID $\downarrow$ & LPIPS $\downarrow$ & SSIM $\uparrow$ & PSNR $\uparrow$ & BG & Body & Bottom & Top & Hair & Scale & All & Body & Bottom & Top & Hair & Action & View & All \\
        \midrule
         & Text & 69.65 & 0.124 & 0.665 & 16.77 & 0.014 & \textbf{0.106} & 0.108 & 0.073 & 0.115 & 0.176 & 0.089 & 51.3 & \textbf{85.7} & \textbf{97.3} & 94.0 & 63.0 & \textbf{100.0} & 81.9 \\
        \rowcolor{pink!30} \multirow{-2}{*}{Original} & w/ ours & \textbf{57.32} & \textbf{0.037} & \textbf{0.800} & \textbf{20.17} & \textbf{0.013} & 0.108 & \textbf{0.104} & \textbf{0.071} & \textbf{0.107} & \textbf{0.024} & \textbf{0.077} & \textbf{55.3} & 83.0 & 96.0 & \textbf{94.7} & \textbf{68.3} & 99.0 & \textbf{82.7} \\
        \midrule
         & Text & 29.91 & 0.118 & 0.684 & 16.94 & \textbf{0.010} & 0.082 & 0.101 & 0.064 & 0.094 & 0.179 & 0.077 & 69.7 & 90.7 & \textbf{99.7} & \textbf{100.0} & 98.7 & 100.0 & 93.1 \\
        \rowcolor{pink!30} \multirow{-2}{*}{Fine-tuned} & w/ ours & \textbf{22.70} & \textbf{0.024} & \textbf{0.869} & \textbf{21.85} & 0.011 & \textbf{0.073} & \textbf{0.098} & \textbf{0.062} & \textbf{0.076} & \textbf{0.011} & \textbf{0.061} & \textbf{76.0} & \textbf{92.0} & 99.3 & 99.7 & \textbf{99.7} & 100.0 & \textbf{94.4} \\
        \bottomrule
    \end{tabular*}
\end{table*}

\section{Implementation Details}
\label{sec:supp-implementation-details}

\subsection{Attribute-Guided Feature Modulation}
\label{sec:supp-attribute-modulation}
We detail the $\operatorname{AdaLN}$ feature update used in the main text. A learned projection $\phi_a$ maps the summary token $\mathbf s$ to an additive adjustment of the pretrained timestep modulation. For a self-attention or feed-forward sublayer $\mathcal B$ with input features $F$, the update is
\begin{equation}
  \begin{aligned}
    (\boldsymbol u,\boldsymbol v,\mathbf g)
      &=\phi_T(\mathbf e^t)+\phi_a(\mathbf s)+\mathbf b,\\
    \widehat F&=(1+\boldsymbol u)\odot\mathrm{LN}(F)+\boldsymbol v,\\
    F'&=F+\mathbf g\odot\mathcal B(\widehat F).
  \end{aligned}
  \label{eq:attribute-adaln}
\end{equation}
Here, $\boldsymbol u$, $\boldsymbol v$, and $\mathbf g$ denote the AdaLN scale, shift, and residual gate~\cite{peebles2023scalable}. The timestep modulation $\phi_T(\mathbf e^t)$ and offsets $\mathbf b$ are inherited from the frozen backbone, while $\phi_a(\mathbf s)$ introduces the conditioning of the summary token. Separate scale, shift, and gate vectors are produced for the self-attention and feed-forward sublayers. We zero-initialize the projection layer $\phi_a$, so the model initially preserves the pretrained modulation.

\subsection{Inference Guidance}
\label{sec:supp-inference-schedule}
\paragraph{Standard guidance for Sprites and fMoW.}
We use standard two-pass classifier-free guidance (CFG)~\cite{ho2021classifierfree}. The conditioned prediction $v_c$ receives text and attributes, and $v_u$ receives null text and null attributes. A single scale $s_p$ guides both inputs at each denoising step $j$, indexed from zero.
\begin{equation}
  \hat v_j=v_u+s_p(v_c-v_u).
  \label{eq:text-cfg}
\end{equation}
We use $s_p=5$ for Sprites and $s_p=1.5$ for fMoW, with the attribute cross-attention residual multiplier fixed at $w_j=1$. Following GLIGEN~\cite{li2023gligen}, we also tested a clipped schedule on fMoW with $w_j=5$ for $j<5$ and $w_j=0$ thereafter. AdaLN stays active, and the two schedules yield similar performance, thus we just use a fixed $w_j$ throughout the denoising process.

\paragraph{Dual guidance for CT-RATE.}
We use dual CFG for our adaptation of Text2CT and Wan baselines to vary the influence of patient attributes while keeping text guidance fixed. Following InstructPix2Pix~\cite[Eq.~3]{brooks2023instructpix2pix}, we isolate the contribution of patient attributes by comparing predictions with and without them under the same text prompt. At each step $j$, we combine predictions for null text ($v_u$), the text alone ($v_p$), and the text with attributes ($v_{p,a}$) as follows.
\begin{equation}
  \hat v_j=v_u+s_p(v_p-v_u)+s_a(j)(v_{p,a}-v_p).
  \label{eq:supp-dual-cfg}
\end{equation}
All predictions share the same noisy latent and native conditioning inputs. In dual CFG on CT-RATE, only $v_{p,a}$ enables attribute modulation and attribute cross-attention. The step-dependent scale $s_a(j)$ denotes the attribute guidance term, and $s_p$ denotes the text guidance term. In the standard CFG for CT-RATE (\cref{eq:text-cfg}), both passes receive the same patient attributes.

In Tables~\ref{tab:ctrate-cfg-comparison} and~\ref{tab:sprites-fmow-cfg-comparison}, $s_{a,0}=s_a(0)$ is the initial attribute guidance scale. For the clip and cosine decay schedules, $K$ is the number of steps in the guidance window ($j=0,\ldots,K-1$). Both schedules set $s_a(j)=0$ from $j=K$ onward.
\begin{itemize}
  \item \textbf{Fixed.} $s_a(j)=s_{a,0}$ at every step.
  \item \textbf{Clip.} $s_a(j)=s_{a,0}$ for $j<K$.
  \item \textbf{Cosine decay.} $s_a(j)=\tfrac{s_{a,0}}{2}[1+\cos(\pi j/K)]$ for $j<K$.
\end{itemize}

Since inference with the CT-RATE model is computationally expensive, we conduct the CFG comparison (in \cref{tab:ctrate-cfg-comparison}) on a subset of 256 patients from the 1,304-patient evaluation set used in the main paper.
For Text2CT, fixed guidance with $s_{a,0}=1$ gives the lowest mean slice FID (0.58 compared with 0.60 under standard CFG). For Wan, cosine decay with $s_{a,0}=3$ and $K=6$ gives the lowest mean slice FID of 0.73, compared with 0.86 for fixed guidance and 0.85 for standard CFG. Thus for each model, we use the best configuration for the evaluation in the main paper, with text guidance fixed at $s_p=5$ for all 25 Euler steps. It is worth noting that MAISI has no text conditioning and thus we use its attribute-conditioned prediction directly.
\begin{table}[!t]
  \caption{FID ($\downarrow$) on 256 matched CT-RATE patients with 25 Euler steps and $s_p=5$. For dual CFG, $s_{a,0}$ is the initial attribute scale. Highlighted rows denote the configs we use in the main paper.}
  \label{tab:ctrate-cfg-comparison}
  \centering
  \footnotesize
  \setlength{\tabcolsep}{2.5pt}
  \renewcommand{\arraystretch}{1.12}
  \begin{tabularx}{\linewidth}{@{}>{\raggedright\arraybackslash}Xccr|rrrr@{}}
    \toprule
    \textbf{CFG setting} & $s_{a,0}$ & $K$ & \textbf{3D} & \textbf{Axial} & \textbf{Coronal} & \textbf{Sagittal} & \textbf{Mean} \\
    \midrule
    \multicolumn{8}{@{}l}{\textbf{Text2CT w/ ours}} \\
    Standard & -- & -- & \textbf{0.12} & 0.78 & 0.49 & 0.53 & 0.60 \\
    \rowcolor{pink!30} Dual, fixed & 1 & -- & \textbf{0.12} & \textbf{0.76} & 0.48 & \textbf{0.51} & \textbf{0.58} \\
    Dual, cosine decay & 3 & 5 & 0.13 & 0.80 & \textbf{0.46} & 0.52 & 0.59 \\
    \midrule
    \multicolumn{8}{@{}l}{\textbf{Wan w/ ours}} \\
    Standard & -- & -- & 0.16 & 0.74 & 0.99 & 0.83 & 0.85 \\
    Dual, fixed & 1 & -- & 0.16 & 0.75 & 1.01 & 0.82 & 0.86 \\
    Dual, clip & 1 & 6 & 0.16 & 0.65 & 0.95 & 0.72 & 0.77 \\
    Dual, cosine decay & 2 & 6 & 0.16 & 0.62 & 0.92 & \textbf{0.69} & 0.74 \\
    \rowcolor{pink!30} Dual, cosine decay & 3 & 6 & 0.16 & \textbf{0.61} & \textbf{0.89} & 0.69 & \textbf{0.73} \\
    \bottomrule
  \end{tabularx}
  \vspace{-2pt}
\end{table}

\paragraph{Dual guidance on Sprites and fMoW.}
Dual CFG yields similar generation quality to standard CFG on Sprites and fMoW (\cref{tab:sprites-fmow-cfg-comparison}), so we retain standard CFG for both datasets. Dual CFG raises attribute accuracy on Sprites by 1.1 percentage points and lowers paired-image recall at rank 10 on fMoW by 2.15 percentage points. For this comparison, we use fixed attribute guidance of $s_a(j)=1$ at every step.
\begin{table}[!t]
  \caption{Standard versus dual CFG on Sprites and fMoW. Dual CFG keeps the initial attribute scale $s_{a,0}=1$ fixed at every denoising step. Sprites is evaluated on 300 held-out clips using 25 Euler steps. Acc.\ denotes the mean classification accuracy over categorical attributes, while MAE denotes the mean absolute error over continuous attributes. fMoW is evaluated on 9,999 test images at $512\times512$ resolution using 20 Euler steps. Highlighted rows denote the configs we use in the main paper.}
  \label{tab:sprites-fmow-cfg-comparison}
  \centering
  \footnotesize
  \setlength{\tabcolsep}{2.5pt}
  \renewcommand{\arraystretch}{1.12}
  \begin{tabularx}{\linewidth}{@{}>{\raggedright\arraybackslash}Xrrrr@{}}
    \toprule
    \textbf{Sprites - CFG setting} & \textbf{FID}$\downarrow$ & \textbf{LPIPS}$\downarrow$ & \textbf{Acc.}$\uparrow$ & \textbf{MAE}$\downarrow$ \\
    \midrule
    \rowcolor{pink!30} Standard, $s_p=5$ & 57.4 & \textbf{0.037} & 82.7 & \textbf{0.077} \\
    Dual, fixed ($s_{a,0}=1$) & \textbf{56.6} & 0.039 & \textbf{83.8} & 0.079 \\
    \midrule
    \textbf{fMoW - CFG setting} & \textbf{FID}$\downarrow$ & \textbf{DINO}$\uparrow$ & \textbf{R@1}$\uparrow$ & \textbf{R@10}$\uparrow$ \\
    \midrule
    \rowcolor{pink!30} Standard, $s_p=1.5$ & \textbf{20.5} & \textbf{0.754} & \textbf{13.5} & \textbf{48.0} \\
    Dual, fixed ($s_{a,0}=1$) & \textbf{20.5} & \textbf{0.754} & 12.4 & 45.9 \\
    \bottomrule
  \end{tabularx}
  \vspace{-2pt}
\end{table}

\subsection{Generation Training and Sampling}
\label{sec:supp-generation-implementation}
\subsubsection{Video Character Generation}
\label{sec:video-character-implementation}
\Cref{tab:sprites-implementation} summarizes training and sampling settings for Sprites. The reported full model freezes the text LoRA and trains the structured modules. Training renders 9,000 eight-frame $64\times64$ clips per epoch from 1,000 identities. The remaining 296 identities supply 512 fixed validation clips and 300 fixed test clips. Per-field dropout is 0.1. A dropped attribute record uses null tokens for all fields and the learned null summary token.
\begin{table}[t]
  \caption{Model configurations, training settings, and evaluation settings for Sprites.}
  \label{tab:sprites-implementation}
  \centering
  \footnotesize
  \setlength{\tabcolsep}{3pt}
  \renewcommand{\arraystretch}{1.08}
  \begin{tabularx}{\linewidth}{@{}p{0.50\linewidth}X@{}}
        \toprule
        Setting & Sprites \\
        \midrule
        \multicolumn{2}{@{}l}{\textbf{Model Configs}} \\
        Backbone & Wan2.1-T2V-1.3B \\
        Structured attributes & 16 numerical \& 6 categorical \\
        Text LoRA (rank / $\alpha$) & 128/128 \\
        Structured encoder & 2-layer MLP, width 256 \\
        Text token limit & 128 \\
        \midrule
        \multicolumn{2}{@{}l}{\textbf{Training}} \\
        Training data & 9,000 clips/epoch \\
        Optimizer & AdamW (0.9, 0.999) \\
        Text LoRA learning rate & $10^{-4}$  \\
        Structured learning rate & $10^{-4}$ \\
        Batch size & 32 \\
        Text baseline's training iterations   & 20K \\
        Our adaptation's training iterations & 20K \\
        Weight decay / grad. clipping & 0.01/1.0 \\
        Condition dropout & 0.1 \\
        EMA decay / seed & 0.999/42 \\
        GPU & A100 (1) \\
        \midrule
        \multicolumn{2}{@{}l}{\textbf{Evaluation}} \\
        Sampler / steps & Euler/25 \\
        CFG & 5 \\
        Residual multiplier $w$ & 1.0 \\
        Evaluation data & 300 \\
        \bottomrule
  \end{tabularx}
\end{table}

For evaluation, we pair generated clips with renders of the same input attributes and reuse the same seeds across models. FID uses InceptionV3 features pooled over frames, and LPIPS, SSIM, and PSNR are computed per frame and averaged. A regressor and a classifier trained separately on the training split provide mean absolute errors for the 16 numerical fields and accuracies for the six categorical fields.

\subsubsection{Satellite Generation}
\label{sec:supp-satellite-implementation}
Both Sana-600M~\cite{xie2025sana} variants receive captions and verbalized metadata. We freeze the pretrained backbone weights, the autoencoder DC-AE, and text encoder Gemma-2. The structured variant also encodes 14 field tokens with a two-layer transformer and conditions the backbone via AdaLN offsets and attribute cross-attention with a learned vector gate per block. Full attribute dropout uses null field tokens and a learned null summary token. \Cref{tab:satellite-implementation} lists the training and sampling settings. Starting from the text baseline, the structured variant trains for 25,000 steps. The evaluated checkpoint is saved at final step.
\begin{table*}[!t]
    \caption{Model configurations, training settings, and evaluation settings for satellite image generation. Parameter counts cover the diffusion transformer and its added modules, excluding the frozen autoencoder and text encoder.}
    \label{tab:satellite-implementation}
    \centering
    \footnotesize
    \setlength{\tabcolsep}{4pt}
    \renewcommand{\arraystretch}{1.08}
    \begin{tabularx}{\textwidth}{@{}p{0.22\textwidth}XX@{}}
        \toprule
        & \multicolumn{2}{c}{Sana-based model} \\
        \cmidrule(lr){2-3}
        Setting & Text baseline & Our variant \\
        \midrule
        \multicolumn{3}{@{}l}{\textbf{Model Configs}} \\
        Backbone & Sana-600M & Sana-600M \\
        Image resolution & $512\times512$ & $512\times512$ \\
        Frozen modules & Pretrained backbone weights, DC-AE, Gemma-2 text encoder & Pretrained backbone weights, DC-AE, Gemma-2 text encoder \\
        Latent shape & $32\times16\times16$ & $32\times16\times16$ \\
        LoRA rank / $\alpha$ & 128/128 & 128/128 (backbone), 64/64 (cloned cross-attention) \\
        Structured attributes & -- & 11 numerical \& 3 categorical \\
        Structured encoder & -- & 2-layer transformer, width 256, 4 heads \\
        Total parameters & 697.0M & 867.5M \\
        Trainable parameters & 105.3M & 127.0M \\
        Text token limit & 384 tokens & 384 tokens \\
        \midrule
        \multicolumn{3}{@{}l}{\textbf{Training}} \\
        Init checkpoint & Pretrained Sana-600M & Sana text-baseline checkpoint \\
        Training data & 200K fMoW images with Gemma-4 rich captions and short captions & Same 200K fMoW images and captions \\
        Caption sampling & Rich / short / empty: 0.7/0.2/0.1 & Rich / short / empty: 0.7/0.2/0.1 \\
        Full text-prompt dropout & 0.1 & 0.1 \\
        Per-field / full-attributes dropout & -- & 0.1/0.1 \\
        Optimizer & AdamW $(0.9,0.999)$ & AdamW $(0.9,0.999)$ \\
        LoRA learning rate & $10^{-4}$ & $10^{-4}$ \\
        Non-LoRA learning rate & -- & $3\times10^{-4}$ (attribute encoder) \\
        Learning-rate schedule & 1K linear warm-up steps; cosine decay to zero & 1K linear warm-up steps; cosine decay to zero \\
        Effective batch size & 64 & 64 \\
        Training steps & 25K & 25K \\
        Gradient clipping & Norm 1.0 & Norm 1.0 \\
        Precision / EMA decay & BF16 autocast, FP32 trainable weights / 0.9999 & BF16 autocast, FP32 trainable weights / 0.9999 \\
        GPU & RTX PRO 6000 Blackwell (1) & RTX PRO 6000 Blackwell (1) \\
        Training time (h) & $\sim4.7$ & $\sim5.8$ \\
        \midrule
        \multicolumn{3}{@{}l}{\textbf{Evaluation}} \\
        Sampler / Steps & Euler/20 & Euler/20 \\
        CFG & 1.5 & 1.5 \\
        Evaluation data & 9,999 & 9,999 \\
        Seed & 42 & 42 \\
        \bottomrule
    \end{tabularx}%
\end{table*}

We evaluate on 9,999 paired $512\times512$ test images. Latitude and longitude are unavailable at test time and use null tokens. FlowSat uses its released checkpoint with the same Gemma-4 captions, and native metadata conditioning. DiffusionSat uses its released 512-pixel checkpoint, captions shortened for its 77-token encoder, and its native metadata. For the main satellite benchmark, we report FID, paired LPIPS, and paired DINOv2 cosine similarity. We rank real images by GeoRSCLIP cosine similarity and report recall of the paired real image at ranks 1 and 10.

\paragraph{Attribute sliders.}
The supplementary fMoW attribute sliders use 20 Euler steps and text CFG scale 1.5. 

\paragraph{Att-Adapter baseline.}
We train Att-Adapter~\cite{cho2025att} on the same fMoW training data using the same Sana image backbone as our method and FlowSat. Att-Adapter retains its own CVAE to represent the attribute conditions and injects them through cross-attention layers. The shared training data and image backbone enable a fair comparison of the structured conditioning modules.

\subsubsection{CT-RATE Generation}
\label{sec:supp-ctrate-implementation}
We linearly resample scans to $512\times512\times128$ in RAS orientation, setting voxel spacing to physical extent divided by target size along each axis. We clip intensities to $[-1000,1000]$~HU and scale to $[-1,1]$. For Wan's causal VAE, we repeat the final slice to obtain 129 frames, satisfying the encoder's temporal-length requirement of $4k+1$. We cache latents from each frozen VAE. \Cref{tab:ctrate-implementation} summarizes training and sampling settings.
\begin{table*}[!t]
    \caption{Model configurations, training settings, and evaluation settings for CT-RATE. The Text2CT and MAISIv2 columns describe our structured adaptation.}
    \label{tab:ctrate-implementation}
    \centering
    \footnotesize
    \setlength{\tabcolsep}{4pt}
    \renewcommand{\arraystretch}{1.08}
    \begin{tabularx}{\textwidth}{@{}p{0.22\textwidth}XXXX@{}}
        \toprule
        & \multicolumn{2}{c}{Wan-based model} & & \\
        \cmidrule(lr){2-3}
        Setting & Text baseline & Our variant & Text2CT & MAISIv2 \\
        \midrule
        \multicolumn{5}{@{}l}{\textbf{Model Configs}} \\
        Backbone & Wan2.1-T2V-1.3B & Wan2.1-T2V-1.3B & 3D U-Net & 3D U-Net \\
        Frozen VAE & Native Wan VAE & Native Wan VAE & Native Text2CT VAE & Native MAISI VAE \\
        Text conditioning & Frozen text encoder & Frozen text encoder and text LoRA & Frozen checkpoint-provided text encoder & None \\
        Structured attributes & -- & 7 numerical \& 19 categorical & 4 numerical \& 19 categorical & 4 numerical \& 19 categorical \\
        Spacing XYZ conditioning & - & Spacing in structured encoder & Native spacing inputs & Native spacing inputs \\
        LoRA rank / $\alpha$ & 128/128 & 64/64 (cloned cross-attention); backbone LoRA frozen & 16/16 & 16/16 \\
        Total parameters & 1,593.98M & 1,908.22M & 235.40M & 193.63M \\
        Trainable parameters & 174.98M & 30.85M & 17.74M & 13.13M \\
        \midrule
        \multicolumn{5}{@{}l}{\textbf{Training}} \\
        Init checkpoint & Pretrained checkpoint & CT-RATE text-baseline checkpoint & Pretrained checkpoint & Pretrained checkpoint \\
        LoRA learning rate & $5\times10^{-5}$ & $10^{-4}$ & $10^{-4}$ & $10^{-4}$ \\
        Non-LoRA learning rate & -- & $10^{-4}$ & $10^{-4}$ & $10^{-4}$ \\
        Effective batch size (BS $\times$ accum.) & $32\;(16\times2)$ & $32\;(16\times2)$ & 32 & 32 \\
        Training iterations & 5K & 10K & 15K & 15K \\
        Optimizer & AdamW $(0.9,0.999)$ & AdamW $(0.9,0.999)$ & AdamW $(0.9,0.999)$ & AdamW $(0.9,0.999)$ \\
        Weight decay & 0.01 & 0.01 & 0.01 & 0.01 \\
        Gradient clipping & Norm 1.0 & Norm 1.0 & Norm 1.0 & Norm 1.0 \\
        Seed & 42 & 42 & 42 & 42 \\
        GPU & B300 252GB (1) & B300 252GB (1) & B300 252GB (1) & B300 252GB (2) \\
        Training time (h) & 75.4 & 242 & 112.9 & 47.5 \\
        \midrule
        \multicolumn{5}{@{}l}{\textbf{Evaluation}} \\
        Sampler / Steps & Euler/25 & Euler/25 & Euler/25 & Euler/30 \\
        Reported checkpoint & 5K & 7.5K & 15K & 15K \\
        Seed & 42 & 42 & 42 & 42 \\
        Text CFG scale $s_p$ & 5 & 5 & 5 & -- \\
        Attribute CFG scale ${s_{a}}$ & -- & 3 with cosine decay over first 6 steps & 1 & -- \\
        \bottomrule
    \end{tabularx}%
\end{table*}

The shared encoder uses 256-dimensional field tokens and a two-layer MLP (\cref{sec:supp-attribute-encoding}). Per-field and full-attribute dropout are both 0.1, and Text2CT and Wan independently drop text with probability 0.1. Full-record dropout bypasses both attribute pathways. Attribute cross-attention uses normalized queries and keys and zero-initialized scalar residual gates.

\paragraph{MAISI and Text2CT structured conditioning.}
\label{sec:supp-maisi-conditioning}
Because MAISI has no text-conditioning pathway, we initialize its attribute cross-attention from pretrained self-attention. Image features supply queries, and a learned projection maps the attribute tokens to the attention width for keys and values. Text2CT initializes its attribute branch from the native text cross-attention. In both models, the zero-initialized summary projection offsets the backbone's timestep embedding. Both retain native CT-modality conditioning and receive the three voxel spacings through native inputs, leaving 23 fields for the structured encoder. We freeze both backbones and apply rank-16 LoRA ($\alpha=16$) to text cross-attention in Text2CT and to native self-attention in MAISI. We directly train the copied attribute-attention projections, token projection, attribute encoder, summary projection, and gates. Both baselines use the officially released checkpoints.

\textbf{Splits and checkpoints.} Text2CT and MAISI use 41,755 training and 4,639 patient-disjoint tuning scans from the official training split. We evaluate all models on 1,304 patients from the official 3,002-scan validation split, taking the first scan by filename per patient. 
Wan's text baseline starts from a pretrained officicial Wan checkpoint.
For our structured Wan, we start from the 5K CT-RATE text EMA checkpoint, freeze the text LoRA, and evaluate the 7.5K EMA checkpoint.

We train in BF16 mixed precision, with FlashAttention4~\cite{zadouri2026flashattention} on Blackwell GPUs. For evaluation, RadImageNet~\cite{radimagenet} FID uses 32 evenly spaced adjacent-slice triplets per volume in each view. 3D FID uses normalized CT-CLIP~\cite{ctclip} embeddings of full volumes.

\subsection{Attribute Encoding}
\label{sec:supp-attribute-encoding}
To process numerical and categorical fields together, as described in the main paper, we map each value $a_i$ to an input token $\tilde{\mathbf e}_i=f_i(a_i)\in\mathbb R^d$. For numerical fields $i\in\mathcal N$, we standardize $a_i$ using its training-set mean $\mu_i$ and standard deviation $\sigma_i$. For even $d$, the numerical encoder uses fixed Fourier features $\psi$ followed by a field-specific MLP
\begin{equation*}
  \begin{aligned}
    f_i(a_i)&=\operatorname{MLP}_i\bigl(\psi(\bar a_i)\bigr),\\
    \bar a_i&=(a_i-\mu_i)/\sigma_i,\\
    \psi(u)&=[\sin(\boldsymbol\omega u),\cos(\boldsymbol\omega u)],\\
    \omega_j&=10000^{-2j/d},\quad j=0,\ldots,d/2-1.
  \end{aligned}
\end{equation*}
Each $\operatorname{MLP}_i$ consists of two width-$d$ linear layers with a SiLU activation between them. For categorical fields $i\in\mathcal C$, $f_i$ is a learned field-specific embedding lookup. For missing fields, we replace $\tilde{\mathbf e}_i$ with a learned null token specific to the field.

To capture relationships between fields, the cross-attribute encoder $\mathcal E$ jointly processes the learned summary token $\mathbf s_0$ and input tokens $\tilde{\mathbf e}_i$ to produce the updated summary $\mathbf s$ and contextualized field tokens $\mathbf e_i$. In CT and video character generation, $\mathcal E$ flattens the input tokens, applies a two-layer MLP with a width-256 bottleneck and GELU activation, and reshapes the output into tokens. For satellite image generation, we use a transformer for $\mathcal E$.

\subsection{CT-RATE Downstream Classification}
\label{sec:supp-ctrate-downstream}
We use downstream abnormality classification to evaluate whether structured conditioning produces synthetic CT scans that are more useful for supervised training.

\paragraph{Data and supervision.}
To measure the effect of augmentation under a fixed real-data budget, we compare 1,000 real scans alone with augmented 1,000 or 5,000 synthetic scans generated by either native or structure-conditioned Text2CT. We use CT-Net~\cite{draelos2021ctnet} for the 18-label abnormality classification task, following the supervised CT-RATE baseline~\cite{hamamci2026generalist}. We generate the synthetic scans using the reports and ground-truth attributes of real scans from the training split. We sample with 25 Euler steps, text guidance of 5, and residual multiplier of 1 for the structured model. CT-Net takes only the generated images as input, while synthetic scans inherit the finding labels of their source patients. We then evaluate on the same 1,304 official-validation patients used for synthesis evaluation.

\paragraph{Architecture and preprocessing.}
To control for classifier and preprocessing effects, all training conditions use the same CT-Net architecture, initialization, and volume preprocessing. CT-Net comprises an ImageNet-pretrained ResNet-18 applied to overlapping axial three-slice inputs, followed by 3D convolutional feature aggregation and an 18-output classifier, both randomly initialized. The classifier head has dimensions $7{,}200\rightarrow128\rightarrow96\rightarrow18$, with dropout of 0.5 after the first two layers. We clip HU to $[-1000,1000]$, use trilinear interpolation to resize volumes to $134\times420\times420$ voxels (axial slices, height, width), apply per-volume min--max normalization, and subtract 0.449. Adjacent axial slices form overlapping three-channel inputs, with boundary replication. We apply no random data augmentation.

\paragraph{Optimization and model selection.}
To apply a common model-selection rule across conditions, we select the checkpoint with the lowest tuning loss. We optimize the entire network using Adam with a constant learning rate of $5\times10^{-5}$, $\beta_1=0.9$, $\beta_2=0.999$, and zero weight decay. The batch size is two, with no gradient accumulation. Augmented batches contain one real and one synthetic volume. The 5K runs use the same source-patient sampling as the 1K runs and choose one of the synthetic patient's five replicas per update. The objective is unweighted mean binary cross-entropy with logits. We clip the global gradient norm to 1.0 and use BF16 autocast with FP32 loss computation. We train with seed 42 for up to 50,000 updates, evaluate tuning loss every 500 updates, and stop after 10 consecutive checks without improvement. We save the latest checkpoint every 100 updates and archive checkpoints every 2,500 updates. The 5K comparison reuses the real-only run.

\paragraph{Evaluation.}
To assess threshold-independent discrimination, we report macro AUROC over the $C=18$ findings. We compute macro F1, precision, and recall at a probability threshold of 0.5.

For finding $c$, let $y_{ic}\in\{0,1\}$ be the ground-truth label for sample $i$ and $\hat{y}_{ic}$ its CT-Net score. Define the positive and negative sets as $P_c=\{i:y_{ic}=1\}$ and $N_c=\{i:y_{ic}=0\}$. The area under the receiver operating characteristic curve (AUROC) measures how often positive samples rank above negative samples, counting each tie as half a correct ranking.
\begin{equation}
  \begin{aligned}
    \operatorname{AUROC}_c
    &= \frac{1}{|P_c|\,|N_c|}
       \sum_{i\in P_c}\sum_{j\in N_c} \\
    &\quad \left[\mathbb{I}(\hat{y}_{ic}>\hat{y}_{jc})
       + \tfrac{1}{2}\mathbb{I}(\hat{y}_{ic}=\hat{y}_{jc})\right],
  \end{aligned}
  \label{eq:supp-auroc-per-class}
\end{equation}
The indicator $\mathbb{I}(\cdot)$ equals 1 when its argument is true and 0 otherwise. Macro AUROC is the unweighted mean of the per-finding scores.
\begin{equation}
  \operatorname{AUROC}
  = \frac{1}{C}\sum_{c=1}^{C}\operatorname{AUROC}_c.
  \label{eq:supp-auroc-macro}
\end{equation}

\section{Dataset Details}
\label{sec:supp-dataset-details}
In the templates below, braces mark sample-specific values and numerical format specifiers indicate display precision. Line breaks are shown for readability.

\subsection{Sprites}
\paragraph{Text conditioning.}
The caption describes the character's appearance, action, view, colors, and scale.
\begin{prompttemplate}
a pixel-art character with body variant \{body\},
bottomwear variant \{bottomwear\}, topwear variant \{topwear\},
hair variant \{hair\}, \{action\} while facing \{view\},
on a background of rgb \{R\} \{G\} \{B\},
with body tinted rgb \{R\} \{G\} \{B\},
bottomwear tinted rgb \{R\} \{G\} \{B\},
topwear tinted rgb \{R\} \{G\} \{B\},
hair tinted rgb \{R\} \{G\} \{B\},
drawn at \{scale\} percent scale.
\end{prompttemplate}

\noindent Each RGB triplet in the template refers to the corresponding background or layer color.
The caption uses $\operatorname{round}(255v)$ for a sampled color channel $v$ and $\operatorname{round}(100s)$ for scale $s$.

\paragraph{Structured attributes.}
The six categorical fields comprise four variant indices from 0 to 5 (body, bottomwear, topwear, and hair), the action (\emph{walking}, \emph{casting a spell}, or \emph{slashing}), and the view (\emph{front}, \emph{left}, or \emph{right}). The 16 numerical fields comprise three background RGB channels sampled from $[0,1]$, 12 tint channels across the four appearance layers sampled from $[0.4,1]$, and character scale sampled from $[0.6,1.15]$.

\subsection{fMoW}
\paragraph{Text conditioning.}
We append the metadata below to the image caption and omit fields with missing values.
\begin{prompttemplate}
Satellite image metadata. Category: \{category\}.
Country: \{country name\}.
Location: latitude \{lat:.2f\}, longitude \{lon:.2f\}.
Date: \{Month\} \{day\}, \{year\}.
Ground sample distance: \{gsd:.2f\} m/pixel.
Cloud cover: \{cloud:.0f\}\%.
Sun elevation: \{sun\_el:.1f\}°.
Sun azimuth: \{sun\_az:.1f\}°.
Off-nadir angle: \{off\_nadir:.1f\}°.
Target azimuth: \{target\_az:.1f\}°.
Scan direction: \{forward|reverse\}.
\end{prompttemplate}

\paragraph{Structured attributes.}
The structured encoder uses 11 numerical fields for geographic location, acquisition date, ground sample distance, cloud cover, and sun and viewing angles. The three categorical fields are scene category, country code, and scan direction.

\subsection{CT-RATE}
\paragraph{Text conditioning.}
The template lists patient attributes, prepared voxel spacing, disease volumes, and finding labels, followed by the lowercased report findings and impressions.
\begin{prompttemplate}
CT scan. Patient: age \{age\} years; sex \{sex\}.
Prepared voxel spacing: X \{spacing\_x\} mm; Y \{spacing\_y\} mm;
Z \{spacing\_z\} mm.

Disease volumes: pleural effusion \{effusion\_volume\} mL;
largest lung nodule \{largest\_nodule\_volume\} mm3;
total lung nodule volume \{total\_nodule\_volume\} mm3.

Findings: medical material \{medical\_material\};
arterial wall calcification \{arterial\_wall\_calcification\};
cardiomegaly \{cardiomegaly\};
pericardial effusion \{pericardial\_effusion\};
coronary artery wall calcification \{coronary\_calcification\};
hiatal hernia \{hiatal\_hernia\};
lymphadenopathy \{lymphadenopathy\};
emphysema \{emphysema\};
atelectasis \{atelectasis\};
lung nodule \{lung\_nodule\};
lung opacity \{lung\_opacity\};
pulmonary fibrotic sequela \{pulmonary\_fibrotic\_sequela\};
pleural effusion \{pleural\_effusion\};
mosaic attenuation pattern \{mosaic\_attenuation\};
peribronchial thickening \{peribronchial\_thickening\};
consolidation \{consolidation\};
bronchiectasis \{bronchiectasis\};
interlobular septal thickening \{septal\_thickening\}.

Report: \{Findings\_EN\} \{Impressions\_EN\}
\end{prompttemplate}

\noindent Numbers are written with up to six significant digits, and each finding is \emph{present} or \emph{absent}.
Missing values are written as \emph{unknown}.

\paragraph{Structured attributes.}
\Cref{tab:ctrate-structured-attributes} lists age, three voxel spacings, three disease-volume measurements, sex, and 18 binary finding labels. Wan-based models encode all 26 fields, whereas Text2CT and MAISIv2 use their native architectural support for the three spacing fields, leaving the remaining 23 fields to the structured encoder. %
\begin{table*}[!t]
    \caption{CT-RATE's structured attributes consists of 7 numerical and 19 categorical fields.}
    \label{tab:ctrate-structured-attributes}
    \centering
    \small
    \setlength{\tabcolsep}{4pt}
    \renewcommand{\arraystretch}{1.15}
    \begin{tabularx}{\textwidth}{@{}ll>{\raggedright\arraybackslash}X@{}}
        \toprule
        Attribute Type & Name & Description \\
        \midrule
        Numerical (7) & Age & Patient age (years) \\
        & Spacing X & Prepared voxel spacing along X (mm) \\
        & Spacing Y & Prepared voxel spacing along Y (mm) \\
        & Spacing Z & Prepared voxel spacing along Z (mm) \\
        & Pleural effusion volume & Pleural effusion volume (mL) \\
        & Largest lung nodule volume & Volume of the largest lung nodule (mm$^3$) \\
        & Total lung nodule volume & Total lung nodule volume (mm$^3$) \\
        \midrule
        Categorical (19) & Sex & Female or male \\
        & Medical material & Absent (0) or present (1) \\
        & Arterial wall calcification & Absent (0) or present (1) \\
        & Cardiomegaly & Absent (0) or present (1) \\
        & Pericardial effusion & Absent (0) or present (1) \\
        & Coronary artery wall calcification & Absent (0) or present (1) \\
        & Hiatal hernia & Absent (0) or present (1) \\
        & Lymphadenopathy & Absent (0) or present (1) \\
        & Emphysema & Absent (0) or present (1) \\
        & Atelectasis & Absent (0) or present (1) \\
        & Lung nodule & Absent (0) or present (1) \\
        & Lung opacity & Absent (0) or present (1) \\
        & Pulmonary fibrotic sequela & Absent (0) or present (1) \\
        & Pleural effusion & Absent (0) or present (1) \\
        & Mosaic attenuation pattern & Absent (0) or present (1) \\
        & Peribronchial thickening & Absent (0) or present (1) \\
        & Consolidation & Absent (0) or present (1) \\
        & Bronchiectasis & Absent (0) or present (1) \\
        & Interlobular septal thickening & Absent (0) or present (1) \\
        \bottomrule
    \end{tabularx}%
\end{table*}

\end{document}